\documentclass{article}

\PassOptionsToPackage{numbers, compress}{natbib}
 \usepackage[preprint]{neurips_2026}

\usepackage[utf8]{inputenc} 
\usepackage[T1]{fontenc}    
\usepackage{hyperref}       
\usepackage{url}            
\usepackage{booktabs}       
\usepackage{amsfonts}       
\usepackage{nicefrac}       
\usepackage{microtype}      
\usepackage{xcolor}         
\usepackage{wrapfig}
\usepackage{caption}

\usepackage{amsmath}
\usepackage{amssymb}
\usepackage{mathtools}
\usepackage{amsthm}

\usepackage{multirow}
\usepackage{makecell}
\usepackage{colortbl}
\usepackage{gensymb}
\usepackage{stmaryrd}
\usepackage{xspace}
\usepackage{enumitem}
\usepackage{ifthen}

\usepackage{algorithm}
\usepackage{algorithmic}

\usepackage[capitalize]{cleveref}

\definecolor{myblue}{rgb}{0.21,0.49,0.74}

\newcommand{\mymethod}{\textsc{Promoter}\xspace}

\newcommand{\adapterfull}{Adaptive Prior Integrator\xspace}
\newcommand{\adapterfullb}{\texorpdfstring{\textbf{Ada}ptive \textbf{P}rior \textbf{I}ntegrator}{Adaptive Prior Integrator}\xspace}
\newcommand{\adapter}{AdaPI\xspace}

\newcommand{\vfmanchoringfull}{Matchability-Anchored Training\xspace}
\newcommand{\vfmanchoringfullb}{\texorpdfstring{\textbf{M}atchability-\textbf{A}nchored \textbf{T}raining}{Matchability-Anchored Training}\xspace}
\newcommand{\vfmanchoring}{MAT\xspace}

\newcommand{\plfilterfull}{Perceptual-Geometric Labeler\xspace}
\newcommand{\plfilterfullb}{\texorpdfstring{\textbf{P}erceptual-\textbf{G}eometric \textbf{L}abeler}{Perceptual-Geometric Labeler}\xspace}
\newcommand{\plfilter}{PGL\xspace}

\newcommand{\kitti}{KITTI}
\newcommand{\nuscenes}{nuScenes}

\newcommand{\leadingtriangle}{$\blacktriangleright$\xspace}

\newcommand{\rgbd}{RGB\nobreakdash-D\xspace}
\newcommand{\scpcr}{SC\textsuperscript{2}-PCR\xspace}

\newcommand\best[1]{\textbf{#1}}

\newcommand{\eg}{\emph{e.g.}\xspace}
\newcommand{\ie}{\emph{i.e.}\xspace}

\renewcommand{\paragraph}[1]{\noindent\textbf{#1}.}

\title{Cross-Modal Prior-Guided Training with Visual Foundation Models for Unsupervised LiDAR Point Cloud Registration}

\author{
	Kezheng Xiong$^{ab}$\thanks{Equal contribution} , Shiyun Xu$^{ab}$\footnotemark[1] ,  Sheng Ao$^{ab}$, Mingming Wang$^{cd}$, Siqi Shen$^{ab}$, \\
  \textbf{Chenglu Wen}$^{ab}$\thanks{Corresponding author} , \textbf{Cheng Wang}$^{ab}$\\
	$^{a}$Fujian Key Laboratory of Urban Intelligent Sensing and Computing, \\ Xiamen University, Xiamen, China. \\
  $^{b}$Key Laboratory of Multimedia Trusted Perception and Efficient Computing, \\ Ministry of Education of China, Xiamen University, Xiamen, China. \\
  $^{c}$School of Vehicle and Mobility, Tsinghua University, Beijing 100084, China. \\
  $^{d}$Guangzhou Automobile Group Co., Ltd. Guangzhou 511434, China. \\
	\texttt{\{xiongkezheng,shiyunxu\}@stu.xmu.edu.cn}\\
  \texttt{wmm24@mails.tsinghua.edu.cn},\\
  \texttt{\{aosh,siqishen,clwen,cwang\}@xmu.edu.cn}\\
}

\begin{document}

\maketitle

\begin{abstract}
  Visual Foundation Models (VFMs) have demonstrated strong capabilities in visual-geometric tasks such as image matching and 3D reconstruction. 
  Recent work has revealed the potential of VFMs in label-free \emph{\textbf{indoor RGB-D}} registration, where the visual modality is intrinsic to the task. A natural question follows: \emph{can this success extend to more challenging \textbf{outdoor} scenarios characterized by sparse, irregular LiDAR data with only partial visual coverage?}
  We answer this with \mymethod, a novel teacher--student framework for unsupervised LiDAR registration that bridges visual priors and sparse LiDAR geometry.
  To leverage pre-trained geometric priors for 3D registration, we must disentangle them from confounding signals introduced by modality and task gaps under partial visual coverage.
  To this end, we introduce a lightweight \adapterfull{} that extracts and integrates these priors into an enhanced teacher, together with a \plfilterfull{} that produces high-quality pseudo-labels.
  For student training, we propose \vfmanchoringfull{} to improve robustness under noisy supervision.
  Experiments on \kitti{} and \nuscenes{} demonstrate state-of-the-art performance and improved scalability across registration models and VFMs, while incurring no additional parameters at inference. 
\end{abstract}

\section{Introduction}

\begin{figure}[htb]
  \centering
  \vspace{-0.3cm}
  \includegraphics[width=1.0\linewidth]{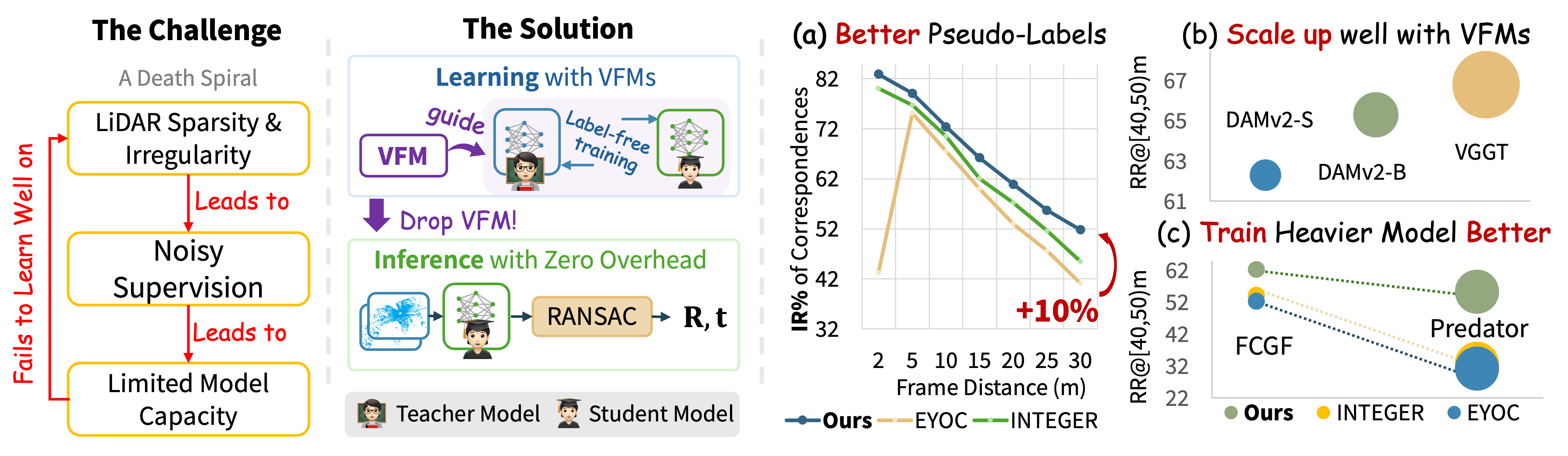}
  \vspace{-0.3cm}
  \caption{
      \textbf{(1) The Challenge.} Existing unsupervised methods can enter a ``death spiral'' that degrades performance.
      \textbf{(2) Our Solution.} 
      \mymethod{} addresses the challenge with even less training time (Sec.~\ref{sec:expr_analysis}), introducing no additional parameters or data modalities at inference.
      \textbf{(3) Results.} \mymethod{} leverages VFMs in unsupervised training, enabling: 
      (a) state-of-the-art pseudo-label quality; 
      (b) effective scaling with stronger VFMs in terms of parameters (DAMv2-S\textrightarrow DAMv2-B) and training recipes (DAMv2-B\textrightarrow VGGT); and 
      (c) improved scalability across registration models.
  }
\label{fig:teaser}
\end{figure}

Point cloud registration is a fundamental task in robotics and autonomous driving~\citep{zhu2022nice,jiang2023se}.
Supervised methods~\citep{xiong2024speal,zeng2025unlocking} have advanced the field but require large datasets with accurate poses, which are costly and often impractical in complex \emph{\textbf{outdoor scenarios}} due to inertial drift and GPS-denied conditions.
Unsupervised methods~\citep{liu2024extend,xiong2024mining} thus emerge as a promising alternative, exploiting self-supervision from the intrinsic geometric cues in point clouds.
However, real-world LiDAR data (\eg, 32-beam low-resolution \nuscenes{}~\citep{caesar2020nuscenes}) are extremely sparse and irregular, which can induce the ``death spiral'' shown in Fig.~\ref{fig:teaser} (Left): weak geometric heuristics produce noisy supervision~\citep{liu2024extend}, which in turn forces reliance on low-capacity backbones (\eg, FCGF) that are less prone to overfitting such noise~\citep{han2018co}.
This dependence on simple models hinders scaling to modern, high-capacity registration architectures and limits the ability to learn effectively from sparse LiDAR.

Can stronger priors break this spiral? Visual Foundation Models (VFMs) have recently transformed computer vision, including visual-geometric tasks such as image matching and 3D reconstruction~\citep{wang2025vggt,wang2024dust3r,yang2024depthv2,leroy2024grounding}.
Trained on vast 2D data, they acquire strong geometric priors with impressive generalization~\citep{wu2025geometry}.
Motivated by this, recent work~\citep{wang2023zero,jiang2025zero} leverages VFMs in unsupervised \emph{indoor \rgbd registration}, demonstrating the strong geometric reasoning potential of VFMs.
This indoor success, however, benefits from the inherent visual modality in \rgbd data, whereas outdoor LiDAR provides sparse geometry with only partial camera overlap. 
Extending this success to outdoor LiDAR is therefore \emph{non-trivial}. The restricted LiDAR-camera overlap yields only limited point-pixel assignments and causes information loss, with the 32-beam LiDAR in \nuscenes{} covering \(\le\)1\% of image pixels. Moreover, 3D-2D projection introduces many-to-one ambiguity that can be amplified by calibration and synchronization errors. Finally, existing VFM-based methods still require VFMs and images \emph{at inference time}, which is costly for resource-constrained deployments (\eg, autonomous vehicles).

To address these challenges, we propose \mymethod{}, a teacher--student framework to \textbf{PRO}be and ta\textbf{M}e ge\textbf{O}me\textbf{T}ric priors from VFMs for unsup\textbf{E}rvised point cloud \textbf{R}egistration.
It achieves strong performance and scales with stronger VFMs, notably improving the trainability of heavier registration models (Fig.~\ref{fig:teaser} (Right)).
The geometric priors provided by VFMs can, however, become entangled with confounding factors (\eg, dynamic objects, lighting, or task-irrelevant semantics) introduced by domain and task gaps, making naive use ineffective.
We therefore introduce a lightweight \adapterfullb (\adapter) that extracts effective priors from the VFM feature space and adaptively integrates them to enhance the teacher.
Next, \plfilterfullb (\plfilter) produces high-fidelity correspondence pseudo-labels using VFMs as an external validation signal~\citep{wang2025vggt}.
For student learning, we formulate \vfmanchoringfullb (\vfmanchoring) to stabilize training under noisy supervision guided by the VFM-enhanced teacher.
Crucially, unlike prior work~\citep{wang2023zero,jiang2025zero,chen2025dinoreg} that requires VFMs at test time, \mymethod{} introduces \emph{\textbf{no additional data or parameters at inference}}, preserving the deployment efficiency of the base registration model.

Extensive experiments on \kitti{} and \nuscenes{} demonstrate state-of-the-art performance, with particularly notable gains on the challenging \nuscenes{} benchmark.
Our method scales across VFMs and improves the trainability of high-capacity registration models.
Our contributions are as follows:
\begin{itemize}[leftmargin=*,noitemsep,topsep=0pt]
\item To our knowledge, we introduce \mymethod{}, the \emph{first} approach to extend the power of VFMs to unsupervised outdoor LiDAR registration \emph{without} sacrificing inference efficiency.
\item We propose a train-only \adapter{} that extracts effective priors from VFMs and adaptively integrates them into a teacher, along with a \plfilter{} that produces reliable pseudo-labels with VFM assistance.
\item We formulate \vfmanchoring{} for student training, enabling robust learning under noisy supervision.
\end{itemize}

\section{Related Works}

\paragraph{Unsupervised Registration}
The high cost of acquiring large-scale datasets with precise pose labels has motivated unsupervised registration.  
Early methods were confined to indoor \rgbd{} data, using visual modalities~\citep{el2021bootstrap} or differentiable rendering~\citep{el2021unsupervisedr,yuan2023pointmbf}.
Early point-cloud-only approaches employ Gaussian Mixture Models~\citep{mei2023unsupervised,huang2022unsupervised}, neighborhood consensus~\citep{shen2022reliable}, or ICP as a reward proxy~\citep{jiang2021sampling};
low-overlap scenarios and the irregularity of LiDAR point clouds, however, violate their design assumptions, leading to failures.
For outdoor LiDAR data, teacher--student frameworks~\citep{yang2021sgp} have been proposed, enhanced with spatial filtering~\citep{liu2024extend}, and later improved with contextual information~\citep{xiong2024mining}.
These methods nonetheless exhibit limited scalability to more complex registration architectures (\ie, largely restricted to FCGF~\citep{choy2019fully}), a key challenge that we address.

\paragraph{Registration with VFMs}
VFMs~\citep{oquab2023dinov2,tschannen2025siglip,yang2024depthv2,wang2025vggt} have advanced various downstream 3D tasks~\citep{zou2025adaco,zhao2025sp3d,jiang2025zero,wang2023zero}. 
\citet{chen2025dinoreg} explored VFMs for \emph{supervised} registration.
Recent methods achieve label-free indoor \rgbd registration by augmenting handcrafted features~\citep{jiang2025zero} or detecting matchable regions~\citep{wang2023zero} using VFMs. However, their success relies on dense point-to-pixel alignment and the availability of images and VFMs at test time, which is less compatible with the sparse LiDAR and partial camera overlap characteristic of outdoor settings.

\begin{figure}[tb]
    \centering
    \vspace{-0.3cm}
    \includegraphics[width=\linewidth]{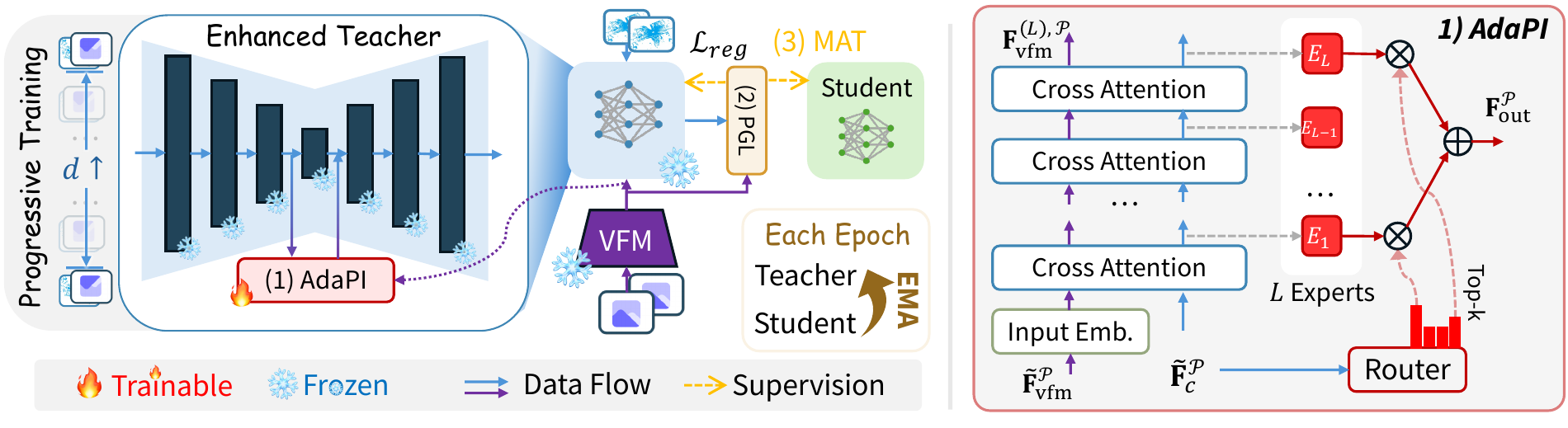}
    \vspace{-0.4cm}
    \caption{\textbf{The Overall Pipeline of \mymethod.} Our (1) \adapter{} first extracts reliable priors from VFMs using 3D geometry and then adaptively integrates them into the teacher. The (2) \plfilter{} then provides robust pseudo-labels for student training using the proposed (3) \vfmanchoring{} objective. }
    \label{fig:pipeline}
\end{figure}

\section{Preliminaries}
\paragraph{Problem Formulation}
Given two point clouds \(\mathcal{P} \in \mathbb{R}^{m \times 3}\) and \(\mathcal{Q} \in \mathbb{R}^{n \times 3}\!\), point cloud registration aims to find the rigid transformation \(\mathbf{T}\! =\! \{\mathbf{R},\! \mathbf{t}\}\!\) that optimally aligns \(\mathcal{P}\) to \(\mathcal{Q}\) with rotation \(\mathbf{R} \!\in\! \mathrm{SO}(3)\) and translation \(\mathbf{t} \!\in\! \mathbb{R}^{3}\).
Accurate registration requires discriminative features for matching, which demands reliable supervision.

\paragraph{3D-2D Projection}
VFMs for visual-geometric tasks (\eg, VGGT~\citep{wang2025vggt}, DepthAnything V2~\citep{yang2024depthv2}) produce pixel-wise features and dense geometric outputs (\eg, depth maps, point maps) using a ViT~\citep{dosovitskiy2020image} with DPT~\citep{ranftl2021vision} heads.
To assign pixel-space outputs to a 3D point \(\mathbf{p}_i\), we project \(\mathbf{p}_i\) onto image-plane coordinates \((u_i, v_i)\) using camera intrinsics \(\mathbf{K}\) and extrinsics \(\mathbf{T}_{\text{cam}}\), and then apply bilinear interpolation to retrieve information from the surrounding pixels.
Due to the sparsity of LiDAR data, only subsets \(\mathcal{V}^{\mathcal{P}} \!\! \subset  \!  \mathcal{P}, \mathcal{V}^{\mathcal{Q}}  \!\!  \subset  \! \mathcal{Q}\) of points fall within the image frustum, posing a challenge for effectively propagating and utilizing VFM-derived information across the full point cloud.

\section{Methods}
\label{sec:methods}

\paragraph{Overall Pipeline of \mymethod}
As shown in Fig.~\ref{fig:pipeline}, for a point cloud pair \((\mathcal{P},\! \mathcal{Q})\) with corresponding images \((\mathcal{I}^{\mathcal{P}}, \mathcal{I}^{\mathcal{Q}})\), \adapter{} (Sec.~\ref{sec:adapter}) enhances the teacher by effectively integrating priors from VFMs.
\plfilter{} (Sec.~\ref{sec:plfilter}) then mines accurate pseudo-labels \(\mathcal{C}\) with the VFM as an external validation signal.
The student is trained using the \vfmanchoring{} objective, and the teacher is updated via the exponential moving average (EMA) of the student, except during the initial warm-up phase (Sec.~\ref{subsec:training}). 
We adopt \emph{progressive training}~\citep{liu2024extend,xiong2024mining} to gradually adapt the student to distant point cloud pairs.
During training, the frame interval \(I\in\mathbb{N}^+,\! I\in[1, I_{\max}]\) is stochastically determined for each pair, with \(I_{\max}\) increasing linearly from 1 to a predefined maximum \(I_{\text{end}}\) over the course of training.  
\(I\! =\!1\) represents easy adjacent frames, while larger \(I\) corresponds to low-overlap (\eg, \(\le\)40\%) and challenging pairs.

\subsection{\adapterfull}
\label{sec:adapter}

\adapter{} is a lightweight, \emph{train-only} module that enhances the teacher for reliable pseudo-labeling. It is \emph{discarded at inference}, introducing zero overhead.
\adapter's design addresses three key challenges that arise when enhancing the teacher with VFMs: 
\textbf{(C1)} Due to the limited FoV overlap between LiDAR and cameras, the number of visible points \(|\mathcal{V}^{\mathcal{P}}|\) can be \textbf{small}, making it difficult to propagate visual priors effectively across the entire point cloud \(\mathcal{P}\);  
\textbf{(C2)} VFM-derived features exhibit \textbf{varying reliability across points} owing to occlusions, domain gaps, and VFM-inherent uncertainties, hindering na\"ive integration; and
\textbf{(C3)} The learning difficulty and matching ambiguity vary significantly across points, necessitating an \textbf{adaptive, per-point enhancement strategy}. 

As illustrated in Fig.~\ref{fig:pipeline} (Right), \adapter{} tackles \textbf{(C1)} by first extracting geometry-aware priors \(\mathbf{F}_{\text{prior}}^{\mathcal{V}^{\mathcal{P}}}\) via \emph{visual input embedding} (``Input Emb.''). These priors then attentively interact with the teacher's features, propagating information to the rest of the point cloud. To address \textbf{(C2--C3)}, we introduce a \emph{mixture of staged experts} that adaptively injects the extracted priors into the teacher through data-driven computation allocation. \emph{Across points}, it dynamically routes computation so that straightforward regions rely on shallow experts while ambiguous points are allocated deeper, more expressive processing; this attenuates the influence of unreliable visual priors, reducing negative transfer. \emph{During training}, as progressive training~\citep{xiong2024mining,liu2024extend} increases task difficulty, \adapter{} helps stabilize optimization by gradually shifting from shallow (fine-grained) to deeper (more abstract) processing~\citep{raghu2021vision,dorszewski2025colors} on a per-point basis (see Sec.~\ref{sec:expr_analysis} for analysis). Coupled with \vfmanchoring, this yields a data-driven curriculum that progressively adjusts the knowledge transferred to the student.

\paragraph{Plugging into the Teacher Model}
\adapter{} is highly versatile and can be plugged into modern feature-pyramid registration models~\citep{huang2021predator,qin2022geometric}. 
As shown in Fig.~\ref{fig:pipeline} (Left), it is inserted at the bottleneck to enhance the coarsest latent features \((\mathbf{F}^{\mathcal{P}}_c, \mathbf{F}^{\mathcal{Q}}_c)\) before standard decoding. This allows refined information to propagate to finer, higher-resolution levels, improving the selectivity of integration while leveraging the teacher's inherent robustness to reduce the risk of feature collapse.

\subsubsection{Visual Input Embedding}
Extracting effective visual embeddings from VFM features for \adapter{} is non-trivial. VFM features originate from dense, textured 2D images, whereas registration operates on sparse, irregular, geometry-only 3D point clouds. 
This domain gap can introduce confounding signals such as dynamic objects, lighting variations, or task-irrelevant semantics, and the one-to-many ambiguity from 3D-2D projection can further hinder na\"ive feature utilization. 

To address this, we first extract VFM features \(\mathbf{F}_{\text{VFM}}^{\mathcal{P}}\) for the visible points \(\mathcal{V}^{\mathcal{P}}\) via 3D-2D projection. Originating from the visual domain, these features lack the explicit local geometric information crucial for registration~\citep{bai2021pointdsc,liu2025liftfeat}, necessitating geometric refinement to compute the final embeddings:
\begin{equation}
\mathbf{F}_{\text{prior}}^{\mathcal{V}^{\mathcal{P}}} = h \left( f(\mathcal{V}^{\mathcal{P}}) \odot g(\mathbf{F}_{\text{VFM}}^{\mathcal{P}}) \right)
\label{eq:fuse}
\end{equation}
where \(f(\cdot)\) is a lightweight graph convolution block~\citep{wang2019dynamic} that efficiently aggregates local geometry, and \(g(\cdot)\) projects \(\mathbf{F}_{\text{VFM}}^{\mathcal{P}}\) into the same dimensionality. These are fused via Hadamard product \(\odot\), and the mapping \(h(\cdot)\) (an MLP) produces the final embedding. 
This fusion is expressive yet efficient because the Hadamard product implicitly maps inputs to a high-dimensional space~\citep{ma2024rewrite}, modeling complex, non-additive interactions without explicitly doubling the feature dimensionality~\citep{ma2024rewrite}. 
The same process is applied to \(\mathcal{Q}\). The resulting embeddings retain rich VFM priors while encoding 3D geometry. Through dense interactions between \(\mathbf{F}_c^{\mathcal{P}}\) and \(\mathbf{F}_{\text{prior}}^{\mathcal{V}^{\mathcal{P}}}\), the subsequent network can suppress visual distractors and amplify relevant geometric signals for registration~\citep{liu2025liftfeat,wang2023featurebooster,bai2021pointdsc}.

\subsubsection{Mixture of Staged Experts}
The first \(m\) of \adapter's \(L_e\) cross-attention blocks~\citep{dosovitskiy2020image,peebles2023scalable} naturally form the \(m\)-th staged expert  {\small\(E_m\)}, whose output {\small\(\mathbf{F}_e^{(m)}\)} represents the teacher features enhanced by \(m\) levels of processing.  
As shown in Fig.~\ref{fig:moe_concept}, unlike conventional parallel~\citep{fedus2022switch,shazeer2017outrageously} or recursive~\citep{bae2025mixture} experts, routing among staged experts encourages \emph{depthwise specialization}: deeper experts build upon shallower ones, capturing increasingly complex relationships and extracting more abstract features~\citep{raghu2021vision,dorszewski2025colors}. 
This data-driven flexibility is critical for adaptive integration.
It is also efficient by construction, since intermediate computations from early blocks are inherently reused by deeper experts.

The lightweight MLP router \(\mathcal{R}\) then predicts routing weights \(\mathbf{W}\) using {\small\(\mathbf{F}_c^{\mathcal{P}}\)}, retaining only the top-\(k_e\) experts per point. We then aggregate expert outputs to derive enhanced teacher features {\small\(\hat{\mathbf{F}}_{c}^{\mathcal{P}}\)}:
\begin{equation}
\textstyle
\mathbf{F}_{\text{aggr}} = \sum_{i=1}^{L_e} \left( \mathbf{W}_{:,i} \odot \mathbf{F}_e^{(i)} \right), \quad \hat{\mathbf{F}}_{c}^{\mathcal{P}} = \mathbf{F}_{c}^{\mathcal{P}} + \alpha \mathbf{W}_0 \mathbf{F}_{\text{aggr}},
\label{eq:final_enhance}
\end{equation}
where \(\odot\) denotes element-wise product. The zero-initialized projection \(\mathbf{W}_0\) provides an initial identity mapping to gradually introduce information from VFMs without destabilizing training, and the scaling factor \(\alpha\)~\citep{hu2022lora} controls the total enhancing strength.  
The resultant features are subsequently passed to the teacher's decoder for standard multi-scale processing (Fig.~\ref{fig:pipeline} (Left)).
The same is applied to \(\mathcal{Q}\), and the updating of \adapter is detailed in Sec.~\ref{subsec:training}.

In addition, we define \(\mathbf{\mathcal{E}}\) to measure the mean processing depth allocated to a point using \(\mathbf{W}\). This metric provides insight into the learning dynamics (see Sec.~\ref{sec:expr_analysis}):
\begin{equation}
\textstyle
\mathbf{\mathcal{E}} = \mathbf{W}\,[1,\ldots,L_e]^\top, \quad \bar{\mathbf{\mathcal{E}}} = (\sum_{p_i \in \mathcal{P}} \mathbf{\mathcal{E}}_i) /|\mathcal{P}|
\label{eq:moe}
\end{equation}

\subsection{\plfilterfull}
\label{sec:plfilter}

\begin{figure}[tb]
  \begin{minipage}[t]{0.46\textwidth}\vspace{0pt}
    \centering
    \includegraphics[width=1.0\linewidth]{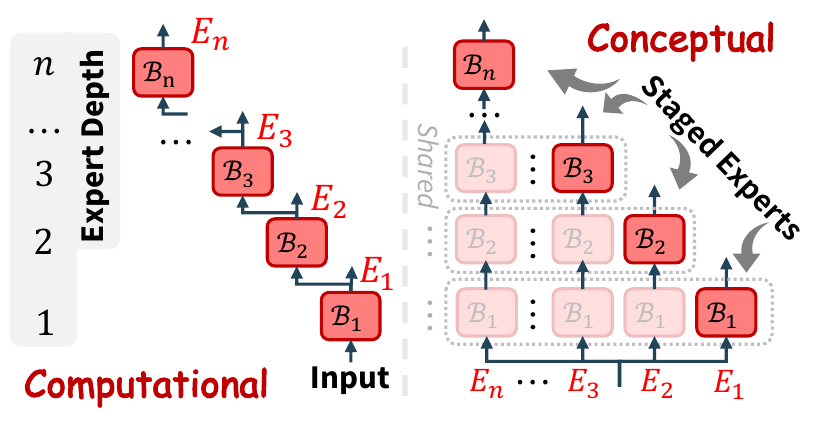}
    \vspace{-0.3cm}
    \caption{\textbf{Computational and Conceptual View of Staged Experts.} 
    Our staged design enables deeper experts to inherit computations from shallower ones. This implicit weight-sharing ensures efficiency while yielding a clear abstraction hierarchy.}
    \label{fig:moe_concept}
  \end{minipage}
  \hfill
  \begin{minipage}[t]{0.52\textwidth}\vspace{0pt}
    \vspace{0pt}
    \begin{algorithm}[H]
      \caption{\plfilterfullb (\plfilter)}
      \label{alg:plfilter}
      \begin{algorithmic}
        \STATE {\bfseries Input:} \(\mathcal{P},\mathcal{Q}\); Initial matching \(\tilde{\mathcal{C}}\); VFM features.
        \STATE {\bfseries Output:} Purified pseudo-labels \(\mathcal{C}\).
        \STATE Generate \(K\) candidates \(\{\mathbf{T}_k\}_{k=1}^K\) utilizing spatial compatibility~\citep{chen2022sc2,zhang20233d,zhang2024fastmac}.
        \FOR{each \(\mathbf{T}_k\)}
          \STATE Warp \(\mathbf{p}' = \mathbf{T}_k\mathbf{p}\) and retrieve their VFM features \(\mathbf{f}_{\text{VFM}}^{\mathbf{p}'_i, k}\).
          \STATE Compute \(s_k^{\text{p}}\) on mutually visible points.
          \STATE Rank \(\mathbf{T}_k\) by \(s_k^{\text{p}} \cdot \text{IC}(\mathbf{T}_k)\).
        \ENDFOR
        \STATE Select \(\mathbf{T}^* = \arg\max_{\mathbf{T}_k} s_k^{\text{p}} \cdot \text{IC}(\mathbf{T}_k)\).
        \STATE Extract final pseudo-labels \(\mathcal{C}\) via NN search.
      \end{algorithmic}
    \end{algorithm}
  \end{minipage}
\end{figure}

Existing unsupervised methods rely exclusively on current teacher features and simple geometric heuristics for pseudo-labeling~\citep{yang2021sgp,xiong2024mining}. This self-referential cycle often suffers from confirmation bias, severely restricting the trainability of high-capacity models.
By contrast, \plfilter{} aims to break this cycle by leveraging VFMs as an independent external validation signal to produce reliable pseudo-labels, as summarized in Alg.~\ref{alg:plfilter}.
Following standard practices~\citep{liu2024extend,xiong2024mining}, we first apply a spatial filter~\citep{liu2024extend} on the initial matches to obtain a reliable subset \(\tilde{\mathcal{C}}\).
Because VFMs possess strong cross-view consistency~\citep{murai2025mast3r}, true geometric matches should also exhibit high \emph{perceptual consistency}. That is, if \(\mathcal{P}\) and \(\mathcal{Q}\) are correctly aligned, the visual features retrieved at the projected 2D locations of the transformed points should be strongly correlated. 
To quantify this for each transformation candidate, we define a simple yet effective \emph{perceptual consistency score} \(s_k^p\) evaluated over the set \(\mathcal{V}_k = \{ p_i \in \mathcal{V}^P \mid \mathbf{T}_k p_i \text{ is visible in view } \mathcal{Q} \}\):
\begin{equation}
\textstyle
s_k^{\text{p}} = \frac{1}{|\mathcal{V}_k|} \sum_{\mathbf{p}_i \in \mathcal{V}_k} ( 1+\cos\big(\mathbf{F}_{\text{VFM}}^{\mathbf{p}_i}, \mathbf{F}_{\text{VFM}}^{\mathbf{p}_i^{'}, k}\big)) /2
\end{equation}
This visual metric \(s_k^p\) provides a complementary signal to the traditional Inlier Count (IC) criterion commonly used in outlier rejection~\citep{chen2022sc2,zhang20233d,zhang2024fastmac}, which relies solely on geometry. 
By ranking transformation candidates using the joint metric \(s_k^{\text{p}} \cdot \text{IC}(\mathbf{T}_k)\), we select \(\mathbf{T}^*\) based on both geometric and visual evidence, exploiting the complementary strengths of the two modalities. 
Finally, following~\citet{liu2024extend}, we extract the final purified pseudo-labels \(\mathcal{C}\) through a nearest-neighbor (NN) search between the transformed point cloud \(\mathcal{P}' = \mathbf{T}^*\mathcal{P}\) and \(\mathcal{Q}\). 

\subsection{Initialization and Training Objectives}
\label{subsec:training}

\paragraph{Teacher Initialization and Updating}
Teacher--student training requires the teacher (including \adapter) to provide sufficiently reliable supervision from the start, making initialization critical.
Prior work initializes the teacher using synthetic data~\citep{xiong2024mining} or identity transformations as ground-truth approximations~\citep{liu2024extend}; these can introduce domain gaps and may encourage early memorization of noise.
In contrast, we find that at the first (\(I=1\)) stage (\ie, consecutive LiDAR frames) of progressive training, \plfilter{} can already mine high-fidelity pseudo-labels by effectively leveraging VFM priors, even when the teacher is untrained.
We thus warm up by optimizing the teacher and \adapter{} without updating the student during this stage.
After warm-up, the teacher is updated only via the student's EMA, while \adapter{} remains trainable to adapt to the evolving training process.

During training, we update \adapter{} with the \emph{native} registration task loss of the underlying registration model, denoted \(\mathcal{L}_{\text{reg}}\).
This preserves \mymethod{}'s versatility across diverse registration models.
\(\mathcal{L}_{\text{reg}}\) of recent registration models is typically a contrastive loss defined on \(\mathcal{C}\) (\eg, Hardest Contrastive Loss~\citep{choy2019fully}, Circle Loss~\citep{huang2021predator,zeng2025unlocking}).  
In addition, we apply a load-balancing loss~\citep{fedus2022switch} \(\mathcal{L}_{\text{load}}\) to encourage utilization of staged experts.
The overall teacher objective is thus
\(
\mathcal{L}_{\text{teacher}} = \mathcal{L}_{\text{reg}} + \lambda_\text{load}\mathcal{L}_{\text{load}}
\)

\paragraph{\vfmanchoringfull for Student}
Existing unsupervised methods either overlook feature-space knowledge transfer~\citep{liu2024extend} or rely on a limited set of anchors~\citep{xiong2024mining}. 
Such designs discard the rich structure in the VFM-enhanced teacher's feature space and are brittle under noisy pseudo-labels.
To address this, we introduce \vfmanchoring{} to directly guide the student in the feature space.
Intuitively, registration depends on point \emph{relations} (\ie, matchability), and the enhanced teacher provides a reliable reference due to its improved matching capability (Fig.~\ref{fig:teaser}).
\citet{park2019relational} pioneered the transfer of \emph{relational} knowledge with dense pairwise similarities, but the $\mathcal{O}(N^2)$ cost is intractable for large-scale outdoor point clouds. 
To overcome this, we introduce an efficient surrogate that replaces dense relational alignment with a sparse objective plus a global structural regularizer $\mathcal{R}_{struct}$, transferring inter-point relations while maintaining computational efficiency:
\begin{equation}
\textstyle
\mathcal{L}_{\text{\vfmanchoring}} = \left( \mathcal{L}_{\text{reg}}(\mathbf{F}_{s}^{\mathcal{P}}, \mathrm{sg}(\mathbf{F}_{t}^{\mathcal{Q}}); \hat{\mathcal{C}}) + \mathcal{L}_{\text{reg}}(\mathrm{sg}(\mathbf{F}_{t}^{\mathcal{P}}), \mathbf{F}_{s}^{\mathcal{Q}}; \hat{\mathcal{C}}) \right)
+ \lambda_{\mathcal{R}}\mathcal{R}_{struct}
\label{eq:mdstlloss}
\end{equation}
Here, \(\hat{\mathcal{C}}\!\subset\!\mathcal{C}\) is a high-confidence subset obtained by mutual NN filtering in the enhanced teacher's feature space on the pseudo-labels \(\mathcal{C}\) from \plfilter, and $\mathrm{sg}(\cdot)$ denotes stop-gradient.
We formulate this bidirectionally by reusing the model's native registration loss $\mathcal{L}_{\text{reg}}$ with cross-model contrastive targets. This design preserves architectural flexibility across diverse registration models (see Sec.~\ref{sec:expr_analysis}).
By forcing the student's features $\mathbf{F}_{s}^{\mathcal{P}}$ to match the enhanced teacher's features $\mathrm{sg}(\mathbf{F}_{t}^{\mathcal{Q}})$ (and vice versa), the first term transfers point matchability. 

While highly efficient, this term confines relations only to \emph{corresponding} points, neglecting the broader topology of the teacher's feature space and leaving the student blind to relations among non-corresponding points. To compensate, $\mathcal{R}_{struct}$ treats the enhanced teacher as a reliable \emph{structural anchor}, aligning the latent space structure using second-order statistics via Gram matrices~\citep{simeoni2025dinov3}:
\begin{equation}
\label{eq:gram_loss}
\textstyle
\mathcal{R}_{struct}  =  (\left\| \mathbf{G}^\mathcal{P}_s \!-\! \mathrm{sg}(\mathbf{G}^\mathcal{P}_t) \right\|_\text{F}^2 \!+\! \left\| \mathbf{G}^\mathcal{Q}_s \!-\! \mathrm{sg}(\mathbf{G}^\mathcal{Q}_t) \right\|_\text{F}^2)/2C^2 
\end{equation}
where {\small$\mathbf{G}_s\! =\!(\mathbf{F}_{s}^{\mathcal{P}})^\top\mathbf{F}_{s}^{\mathcal{P}}/N \!\in\! \mathbb{R}^{C \times C}$} is the normalized student Gram matrix computed from {\small \(\mathbf{F}_{s}^{\mathcal{P}} \!\in\! \mathbb{R}^{N \times C}\)}; other terms are computed similarly. In theory, minimizing Eq.~\eqref{eq:gram_loss} is equivalent to minimizing the Maximum Mean Discrepancy with a second-order polynomial kernel~\citep{li2017demystifying}, which is effective for aligning the global second-order statistical distributions of the two latent spaces. With \(\lambda_{\mathcal{R}}\) as the weight for \(\mathcal{R}_{struct}\) and \(\lambda_{\text{\vfmanchoring}}\) as the balance factor,
the complete student training objective is therefore 
\(
\textstyle
\mathcal{L}_{\text{student}} = \mathcal{L}_{\text{reg}} + \lambda_{\text{\vfmanchoring}} \mathcal{L}_{\text{\vfmanchoring}}
\label{eq:full_loss}
\).

\begin{table}[tb]
  \centering
  \renewcommand{\arraystretch}{0.9}
  \caption{
  \textbf{Comparisons with State-of-the-Art Methods.} ``\checkmark'' in the column ``U'' denotes the methods are \emph{Unsupervised}.
  Otherwise, they are supervised.
  The best \emph{unsupervised} results are highlighted in bold.
  ``\kitti \textrightarrow \nuscenes'' denotes generalizability results from \kitti{} to \nuscenes.}
  \label{tbl:overallperf}
  \begin{tabular}{llccccccc}
    \toprule
    \multirow{2}{*}{Dataset}  & \multirow{2}{*}{Method} & \multirow{2}{*}{U} & \multirow{2}{*}{mRR} & \multicolumn{5}{c}{RR\(@ d\in\)}  \\
    \cmidrule{5-9}
    & & & & \(\left[5, 10\right)\) & \(\left[10, 20\right)\) & \(\left[20, 30\right)\) & \(\left[30, 40\right)\) & \(\left[40, 50\right)\) \\
    \midrule
    \multirow{8}{*}{\kitti} & FCGF & -- & 77.4 & 98.4 & 95.3 & 86.8 & 69.7 & 36.9 \\
    &FCGF+C & -- & 84.6 & 100.0 & 97.5 & 90.1 & 79.1 & 56.3 \\
    &Predator & -- & 87.9 & 100.0 & 98.6 & 97.1 & 80.6 & 63.1 \\
    &SpinNet & -- & 39.1 & 99.1 & 82.5 & 13.7 & 0.0 & 0.0 \\
    &D3Feat & -- & 66.4 & 99.8 & 98.2 & 90.7 & 38.6 & 4.5 \\
    &CoFiNet & -- & 82.1 & 99.9 & 99.1 & 94.1 & 78.6 & 38.7 \\
    &GeoTrans. & -- & 42.2 & 100.0 & 93.9 & 16.6 & 0.7 & 0.0 \\
    \cmidrule{2-9}
    & EYOC & \checkmark & 83.2 & \best{99.5} & 96.6& 89.1 & 78.6 & 52.3 \\
    & RIENet & \checkmark & 50.7 & 96.3 & 72.1 & 38.2 & 24.4 & 22.6 \\
    & INTEGER & \checkmark & 84.0 & \best{99.5} & 97.1 & 89.6 & 79.6 & 54.2\\
    \cmidrule{2-9}
    \rowcolor{myblue!8} & \mymethod & \checkmark & \best{86.5} & \best{99.5} & \best{97.5} & \best{90.6} & \best{81.6} & \best{63.3} \\
    \midrule
    \multirow{5}{*}{\nuscenes} & FCGF & -- & 39.5 & 87.9 & 63.9 & 23.6 & 11.8 & 10.2  \\
    &FCGF+C & -- & 59.3 & 96.2 & 85.1 & 59.6 & 35.8 & 20.0 \\
    &Predator & -- & 51.0 & 99.7 & 72.2 & 52.8 & 16.2 & 14.3 \\
    \cmidrule{2-9}
    & EYOC & \checkmark & 61.7 & 96.7 & 85.6 & 61.8 & 37.5 & 26.9 \\
    & RIENet & \checkmark & 47.1 & 96.5 & 57.9 & 36.6 & 25.8 & 18.9 \\
    & INTEGER & \checkmark &  63.2 & 97.1 & 86.9 & 62.9 & 39.6 & 29.4 \\
    \cmidrule{2-9}
    \rowcolor{myblue!8} & \mymethod & \checkmark & \best{72.0} & \best{98.9} & \best{88.4} & \best{72.5} & \best{54.6} & \best{45.5} \\
    \midrule
    \multirow{3}{*}{\shortstack[c]{\kitti \\ \textdownarrow \\ \nuscenes}} & EYOC & \checkmark & 55.3 & 96.2 & 75.6 & 58.7 & 26.6 & 19.7\\
    & RIENet & \checkmark & 46.2 & 83.3 & 73.2 & 43.5 & 19.8 & 11.1 \\
    & INTEGER & \checkmark & 62.5 & 97.5 & 84.6 & 62.6 & 37.8 & 30.2 \\
    \cmidrule{2-9}
    \rowcolor{myblue!8} & \mymethod & \checkmark & \best{66.1} & \best{99.5} & \best{87.6} & \best{68.2} & \best{40.5} & \best{34.5}  \\
    \bottomrule
  \end{tabular}
\end{table}

\section{Experiments}
\label{sec:expr}

We evaluate \mymethod{} on two challenging datasets, \kitti~\citep{geiger2012we} and \nuscenes~\citep{caesar2020nuscenes}, following their official splits.
The evaluation protocol follows the standard settings of existing unsupervised work for outdoor LiDAR scenarios~\citep{liu2024extend,xiong2024mining}.
Implementation details, hyperparameters, and experimental setups are provided in App.~Sec.~\ref{sec:impl_details}.

\paragraph{Image Usage} 
\kitti{} provides only front-facing cameras, while \nuscenes{} has multiple camera views. 
For fair comparison and robustness validation, we use images from the left rectified color camera for \kitti{} and the front camera for \nuscenes{}.
Additional cameras could improve performance with richer priors but introduce computational overhead, which we leave to future work (see App.~Sec.~\ref{sec:dataset}).

\paragraph{Metrics}
Following \citep{qin2022geometric,zeng2025unlocking,huang2021predator}, we report \emph{Relative Rotation Error} (RRE) and \emph{Relative Translation Error} (RTE) on successful pairs~\citep{huang2021predator,qin2022geometric,zeng2025unlocking}. The criteria for \emph{Registration Recall} (RR) are \(\mathrm{RRE}<5\degree \wedge \mathrm{RTE}<2\mathrm{m}\).
For challenging distant scenarios, following \citet{liu2024extend,xiong2024mining}, we report \(\mathrm{RR}@\left[d_1,d_2\right)\) for pairs with distance \(d\in\left[d_1,d_2\right)\) and \emph{mean RR} (mRR), averaged across all \(\left[d_1,d_2\right)\) intervals.
Following \citet{liu2024extend,xiong2024mining}, pseudo-label quality is measured by the teacher's \emph{Inlier Ratio} (IR) at the first teacher--student training epoch (tIR@1st Epoch).

\paragraph{Baselines} 
Following existing outdoor unsupervised methods~\citep{liu2024extend,xiong2024mining}, we compare with supervised methods FCGF~\citep{choy2019fully}, Predator~\citep{huang2021predator}, SpinNet~\citep{spinnet}, D3Feat~\citep{bai2020d3feat}, CoFiNet~\citep{yu2021cofinet}, and Geometric Transformer (GeoTrans.)~\citep{qin2022geometric}. 
We also report FCGF+C, an FCGF trained with progressive training as in \citet{liu2024extend}.
For unsupervised methods, we compare with RIENet~\citep{shen2022reliable}, EYOC~\citep{liu2024extend}, and INTEGER~\citep{xiong2024mining}.
We use the FCGF model and RANSAC for pose estimation unless otherwise specified, enabling fair comparison.

\subsection{Main Results}
\label{sec:expr_results}

\paragraph{Overall Performance}
Quantitative results are shown in Tab.~\ref{tbl:overallperf}.
\mymethod{} achieves state-of-the-art (SoTA) performance on both datasets.
Improvements are particularly notable in challenging distant scenarios on the \nuscenes{} dataset, demonstrating \mymethod{}'s ability to handle sparse, irregular, low-resolution (32-beam only) LiDAR data.
We achieve this with a relatively \emph{small} VFM (DAMv2-S) and registration model (FCGF), showing high efficiency.
In Fig.~\ref{fig:qualitative}, we provide qualitative results on \kitti.
Point colors are derived from t-SNE~\citep{hinton2002stochastic} of extracted features. \mymethod{}'s effective use of VFMs yields student features with clear cross-frame consistency, leading to accurate registration. 
Additional qualitative results are provided in App.~Sec.~\ref{sec:add_expr}.

\paragraph{Generalization Across Datasets}
Cross-dataset generalization is a critical challenge for learning-based registration~\citep{zeng2025unlocking,liu2024extend,huang2021predator,spinnet,spinnet-tpami,buffer}.
When trained on \kitti{} and tested on \nuscenes{}, \mymethod{} outperforms existing methods by clear margins, especially in distant scenarios (\eg, +4.3\% in \(\mathrm{RR}@[40,50)\)). This demonstrates improved robustness to domain gaps arising from different LiDAR resolutions (\kitti{}'s 64 beams vs.\ \nuscenes{}'s 32 beams) and scene characteristics, indicating that \mymethod{} successfully transfers generalizable knowledge from VFMs~\citep{oquab2023dinov2} to the student.

\begin{table}[tb]
  \begin{minipage}[t]{0.46\textwidth}\vspace{0.0cm}
  \centering
  \setlength{\tabcolsep}{1.6pt}
  \renewcommand{\arraystretch}{0.9}
  \caption{\textbf{Wall-Clock Efficiency Comparison.} Training/testing times on \kitti{}. We show the difference (\(\Delta\%\)) with recent state-of-the-art INTEGER (marked `$\star$')~\citep{xiong2024mining}.}
  \small{
  \begin{tabular}{lcccc}
    \toprule
    Methods & mRR\% & \makecell{RR@\(d\in\)\\\([40,50)\)} & \makecell{Training\\(h)} & \makecell{Testing \\ (s/pair)} \\
    \midrule
    EYOC & 83.2 & 52.3 & \textbf{44.9} & \multirow{3}{*}{$\sim$0.16} \\
    INTEGER$^\star$ & 84.0 & 54.2 & 76.0 & \\
    \mymethod & \textbf{86.5} & \textbf{63.3} & 60.6 & \\
    \cmidrule{1-4}
    \rowcolor{red!8} $\Delta\%$ vs.\ $\star$ & +2.5\% & +9.1\% & -20\% & -- \\
    \bottomrule
  \end{tabular}}
  \end{minipage}
  \hfill
  \begin{minipage}[t]{0.52\textwidth}\vspace{0.0cm}
  \centering
  \vspace{-0.1cm}
  \includegraphics[width=1.0\linewidth]{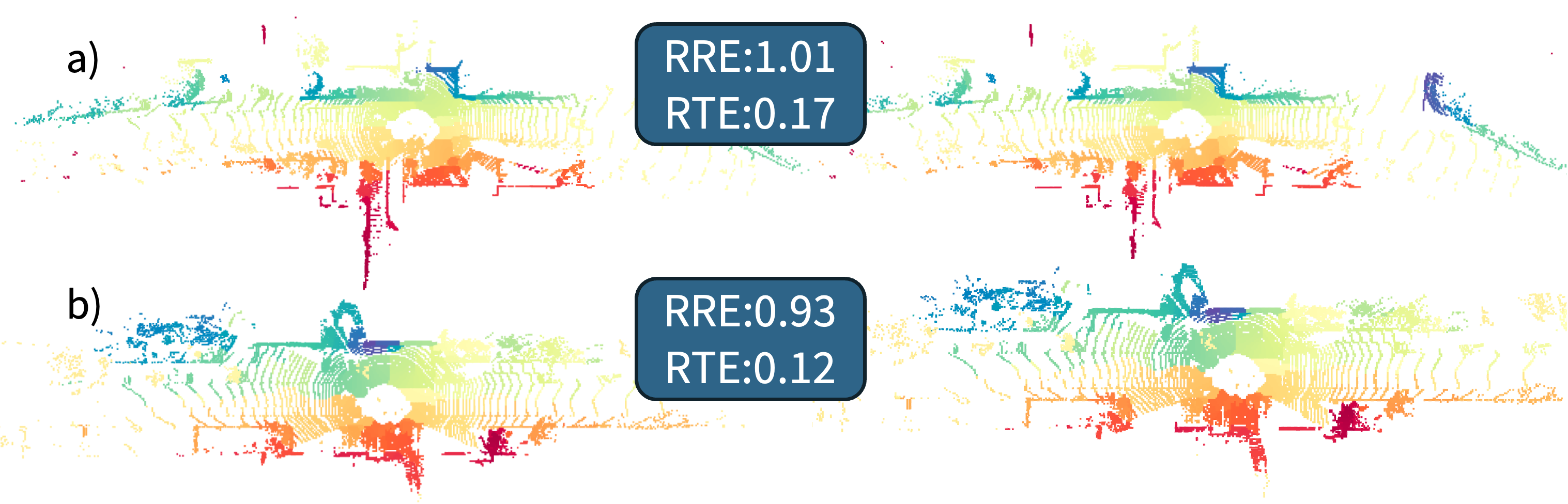}
  \vspace{-0.05cm}
  \captionof{figure}{\textbf{Qualitative Results on \kitti{}.} We provide qualitative results on \kitti{}. Following \citet{choy2019fully}, colors are derived from t-SNE~\citep{hinton2002stochastic} of extracted features.}
  \label{fig:qualitative}
  \end{minipage}
\end{table}

\paragraph{Improved Computational Efficiency}
Despite leveraging VFMs, \mymethod{} \emph{reduces training time} relative to the prior SoTA INTEGER~\citep{xiong2024mining}, which relies on time-consuming iterative label mining and per-batch full-teacher adaptation. Their learning process is less stable than ours and requires more training epochs.
Our inference efficiency matches the original FCGF~\citep{choy2019fully}, since VFMs and \adapter{} are used only during training and discarded at inference.

\subsection{Performance Scaling and Adaptability}

\begin{table}[t]
  \begin{minipage}[t]{0.48\textwidth}
  \centering
  \setlength{\tabcolsep}{1.5pt}
  \renewcommand{\arraystretch}{0.9}
  \caption{\textbf{Scaling with VFMs.} All results use FCGF.
  ``*'' means that feature maps are interpolated to match the input image resolutions.
  }
  \small{
  \begin{tabular}{llcccccc}
    \toprule
    \multirow{2}{*}{} & \multirow{2}{*}{VFM} & \multirow{2}{*}{\#Params} & \multirow{2}{*}{mRR} & \multicolumn{3}{c}{\(d\in [40, 50)\)} \\
    \cmidrule{5-7}
    & & & & RR & RRE & RTE  \\
    \midrule
    \multicolumn{7}{l}{\leadingtriangle \textit{VFMs for Visual-Geometric Tasks}} \\
    a) & DAMv2-S & 24.8M & 86.5 & 63.3 & 1.03 & 0.56 \\
    b) & DAMv2-B & 97.5M & 87.2 & 65.8 & 0.98 & 0.55 \\
    \rowcolor{myblue!10} c) & VGGT & 0.94B & \best{87.5}  & \best{67.3} & \best{0.91} & \best{0.52} \\
    \midrule
    \multicolumn{7}{l}{\leadingtriangle\textit{Other Visual Model Baselines}} \\
    d) & DINOv2-B* & 86.1M & 86.2 & 62.8 & 1.17 & 0.55 \\
    e) & EfficientNet-B7* & 66.0M & \multicolumn{4}{c}{\textit{Failed to Converge}}  \\
    \bottomrule
  \end{tabular}}
  \label{tbl:scalevfm}
  \end{minipage}
  \hfill
  \begin{minipage}[t]{0.5\textwidth}
    \centering
  \setlength{\tabcolsep}{1.5pt}
  \renewcommand{\arraystretch}{0.95}
  \caption{\textbf{Adaptability Across Registration (Reg.) Models.} \mymethod{} improves trainability of high-capacity Predator model, where existing unsupervised methods struggle.}
  \small{
  \begin{tabular}{llcccccc}
    \toprule
    \multirow{2}{*}{Method} & \multirow{2}{*}{\makecell{Reg.\\Model}} & \multirow{2}{*}{\#Params} & \multirow{2}{*}{mRR} & \multicolumn{3}{c}{\(d\in [40, 50)\)} \\
    \cmidrule{5-7}
    & & & & RR & RRE & RTE  \\
    \midrule
    \multirow{2}{*}{\mymethod} & FCGF & 8.76M & 86.5 & 63.3 & 1.03 & \best{0.56} \\
    & D3Feat & 14.79M & \best{87.3} & \best{66.3} & \best{0.95} & \best{0.56} \\
    \midrule
    EYOC & \multirow{3}{*}{Predator} & \multirow{3}{*}{22.77M} & 61.1 & 31.2 & 1.81 & 0.65 \\
    INTEGER & & & 61.6 & 32.7 & 1.38 & \best{0.59} \\
    \rowcolor{myblue!8}\mymethod & & & \best{84.3} & \best{55.8} & \best{1.36} & 0.61\\
    \bottomrule
  \end{tabular}}
  \label{tbl:scalepcr}
  \end{minipage}
\end{table}

\paragraph{Scaling with VFMs} 
In Tab.~\ref{tbl:scalevfm}, \mymethod{} scales effectively with increasingly powerful VFMs.
From DAMv2-S (a) to the larger DAMv2-B (b) and the more extensively trained VGGT (c), performance improves consistently.
VGGT's advantage over DAMv2-B likely stems from its extensive multi-task training recipe, which includes a point tracking task that encourages cross-frame feature consistency.
We also test DINOv2 (d), a \emph{general-purpose} VFM, and EfficientNet-B7 (e), a conventional CNN \emph{with comparable parameters}.
Using EfficientNet leads to convergence failure, whereas DINOv2 achieves reasonable performance, slightly below that of visual-geometric VFMs.
DINOv2's capability for matching and depth estimation via linear probing~\citep{oquab2023dinov2} suggests it partially captures geometric priors despite not being specifically designed for visual-geometric tasks.
EfficientNet likely lacks such priors due to its limited training scale, causing convergence failure. See App.~Sec.~\ref{sec:cnn_failure} for further discussion.

\paragraph{Adaptability Across Registration Models}  
In Tab.~\ref{tbl:scalepcr}, \mymethod{} adapts well to various registration architectures, surpassing existing unsupervised methods. 
We evaluate the fully-convolutional FCGF, the joint detection-description D3Feat, and the attention-based Predator. 
Performance improves with the larger D3Feat model.
Training the sophisticated, high-capacity Predator (2.6\(\times\) FCGF's parameters) is particularly challenging for unsupervised methods. 
While prior methods struggle, \mymethod{} demonstrates \emph{improved} trainability on heavy models, with moderate performance drops relative to FCGF, while substantially closing the gap to the supervised Predator baseline (Tab.~\ref{tbl:overallperf}). This opens avenues for future work to close the remaining gap.

\begin{figure}[tb]
  \centering
  \vspace{-0.2cm}
  \includegraphics[width=0.85\linewidth]{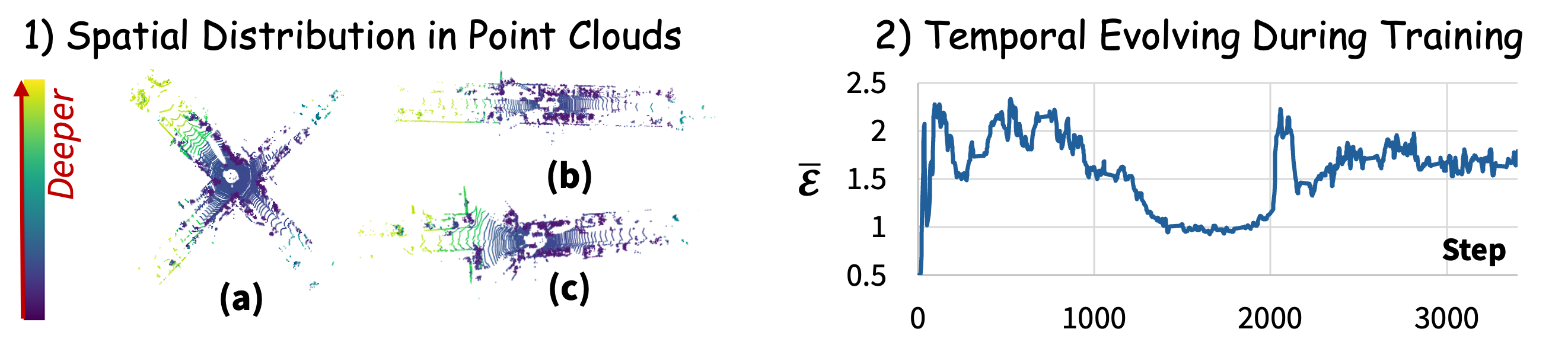}
  \vspace{-0.2cm}
  \caption{\textbf{Expert Routing Behaviors.} \emph{Left}: spatial distribution of routing depths on \kitti; \emph{Right}: \adapter{}'s mean effective depths \(\bar{\mathcal{E}}\) per step in the early training stages of progressive training.}
  \label{fig:moedepth}
\end{figure}

\subsection{Analysis of \adapter's Expert Routing Behavior}
\label{sec:expr_analysis}

Architectural dynamism is a key feature of \adapter{}.
Fig.~\ref{fig:moedepth} (Right) shows \adapter{}'s mean effective depth \(\bar{\mathcal{E}}\) evolving per step (Eq.~\eqref{eq:moe}) during the first two stages of progressive training with \(k_e\! =\!2\). Across stages, the router shifts toward deeper depths (more interactions) when supervision becomes harder (\ie, larger \(d\)) and then gradually returns to shallower processing (retaining more original details) as the teacher stabilizes, reflecting a training-time curriculum that regulates prior injection for stable learning.
Fig.~\ref{fig:moedepth} (Left) shows the spatial distribution of routing depths across representative \kitti{} scenes. Distinctive structures (\eg, buildings, trees) route to shallow experts, indicating that salient regions need minimal refinement, whereas sparse or planar regions route to deeper experts to resolve ambiguities. We also observe deeper routing patterns for camera-visible points with degraded cues (occlusion, motion blur, lighting) and for points outside the camera FoV, where multiple interactions are needed for information propagation. These patterns jointly support our design of adaptive, data-driven per-point integration. As a result, dynamic routing outperforms static, hand-crafted depth schedules (Tab.~\ref{tbl:ablation}) and \textbf{stabilizes learning dynamics} by effectively ensuring a discriminative feature space in early training. We further visualize this effect in App.~Sec.~\ref{app:feature_stabilizer}.

\subsection{Ablation Study}
\begin{wraptable}{r}{0.52\textwidth}
  \vspace{-0.5cm}
  \centering
  \setlength{\tabcolsep}{1.4pt}
  \renewcommand{\arraystretch}{0.95}
  \caption{\textbf{Ablation Study on \kitti{}.}}
  \small{
  \begin{tabular}{lp{1cm}cccc}
    \toprule
    \multirow{2}{*}{Methods} & {\small{tIR@1\textsuperscript{st}}} & \multirow{2}{*}{mRR} & \multicolumn{3}{c}{\(d\in\left[40,50\right)\)} \\ 
    \cmidrule{4-6}
    & Epoch & & RR & RRE & RTE \\
    \midrule
    w/o input emb. in \adapter  & 80.6 & 85.4 & 60.8 &  1.08 & 0.59 \\
    \rowcolor{gray!10} Eq.~\eqref{eq:fuse}:\(\odot\) \textrightarrow addition & 80.3 & 85.6 & 60.3 & 1.13 & 0.57 \\
    \rowcolor{gray!10} Eq.~\eqref{eq:fuse}:\(\odot\) \textrightarrow concat. & 81.5 & 85.7 & 60.8 & 1.17 & 0.55 \\
    \midrule
    w/o routing in \adapter & 76.9 & 84.5 & 58.8 & 1.05 & 0.56  \\
    \rowcolor{gray!10} linearly-rising routing & 81.1 & 85.5 & 61.3 & 1.03 & 0.61  \\
    \rowcolor{gray!10} linearly-falling routing & 80.3 & 83.4 & 57.9 & 1.32 & 0.59  \\
    \midrule
    w/o \vfmanchoring & 82.8 & 83.9 & 58.3 & 1.16 & 0.56 \\
    \rowcolor{gray!10} \vfmanchoring w/o \(\mathcal{R}\) & 82.8 & 85.1 & 60.8 & 1.07 & 0.72\\
    \rowcolor{gray!10} \vfmanchoring w/ \(\mathcal{R}\) only & 82.8 & 85.3 & 60.3 & 1.03 & 0.61\\
    \midrule
    w/o \plfilter  & 79.5 & 84.9 & 59.8 & 1.12 & 0.58 \\
    \midrule
    \rowcolor{myblue!8} Full \mymethod & 82.8 & 86.5 & 63.3 & 1.03 & 0.56 \\
    \bottomrule
  \end{tabular}}
  \label{tbl:ablation}
  \vspace{-0.5cm}
\end{wraptable}
We conduct extensive ablation studies on \kitti{}.
In Tab.~\ref{tbl:ablation}, replacing the \emph{visual input embedding} with a direct MLP or using alternative fusion mechanisms degrades performance, indicating the necessity of local geometric aggregation.
\adapter{}'s dynamic routing is crucial: removing it and routing to maximum depth in a static manner causes a large performance drop, while na\"ive hard-coded depth schedules underperform. In particular, the linearly-falling strategy, which contradicts the observation in Fig.~\ref{fig:moedepth}, fails by a large margin, underscoring the importance of data-driven adaptability.
\plfilter{} is essential for pseudo-label quality, substantially improving the teacher's initial pseudo-labels.
The \vfmanchoring{} objective is crucial for robust learning; all its variants degrade distant-range results.

\section{Conclusion}
In this paper, we presented \mymethod, which extracts geometric priors from VFMs and tames them through a concise \adapter{} to enhance the teacher.
\plfilter{} generates high-quality pseudo-labels, and the student is trained robustly via the \vfmanchoring{} objective.
Experiments show state-of-the-art performance, improved scalability to heavier registration models and stronger VFMs, and high efficiency with no inference-time overhead.
With its improved scaling and adaptability, \mymethod{} highlights new opportunities in the challenging unsupervised LiDAR registration.
To our knowledge, it is the first unsupervised point cloud registration method to leverage VFMs for outdoor LiDAR data.

\section{Acknowledgements}
This work was supported by the National Natural Science Foundation of China (No.42571514).
This work was partially supported by the National Natural Science Foundation of China (No. 62501502)

\bibliography{neurips_2026}


\appendix
\clearpage

The Appendix is organized as follows: \cref{sec:add_related} provides additional related works; \cref{sec:dataset} details the datasets and justifies our camera usage; \cref{sec:impl_details,sec:expr_setup} provide implementation and experimental details; \cref{sec:design_choices} offers deeper insights into \mymethod{}'s components; \cref{sec:networks} describes the registration models we use; \cref{sec:cnn_failure} analyzes why conventional CNNs fail (supporting our VFM hypothesis); \cref{sec:add_expr} presents additional experiments; and \cref{sec:limitations} discusses limitations and future work.

\section{Additional Related Works}
\label{sec:add_related}

\paragraph{Learning-Based Registration}
Learning-based methods typically follow two main paradigms.
Direct regression methods~\citep{xu2021omnet,aoki2019pointnetlk,huang2020feature} predict transformations from global features; they are efficient but often struggle with large-scale, low-overlap scenarios. 
Correspondence-based methods~\citep{choy2019fully,deng2018ppf,gojcic2019perfect,qin2022geometric,yew2022regtr,yu2023peal,xiong2024speal} first establish point correspondences before computing transformations, and have demonstrated strong performance.

\paragraph{Robust Pose Estimators}
Robustly estimating transformations from noisy initial correspondences is another critical direction, with learning-based estimators~\citep{bai2021pointdsc,choy2020deep,lee2021deep} often surpassing traditional approaches~\citep{fischler1981random}.
Recently, non-parametric methods have achieved efficient inlier selection using spatial compatibility~\citep{chen2022sc2} and graph structures~\citep{zhang20233d,zhang2024fastmac}.

\begin{figure}[tb]
    \centering
    \includegraphics[width=0.5\linewidth]{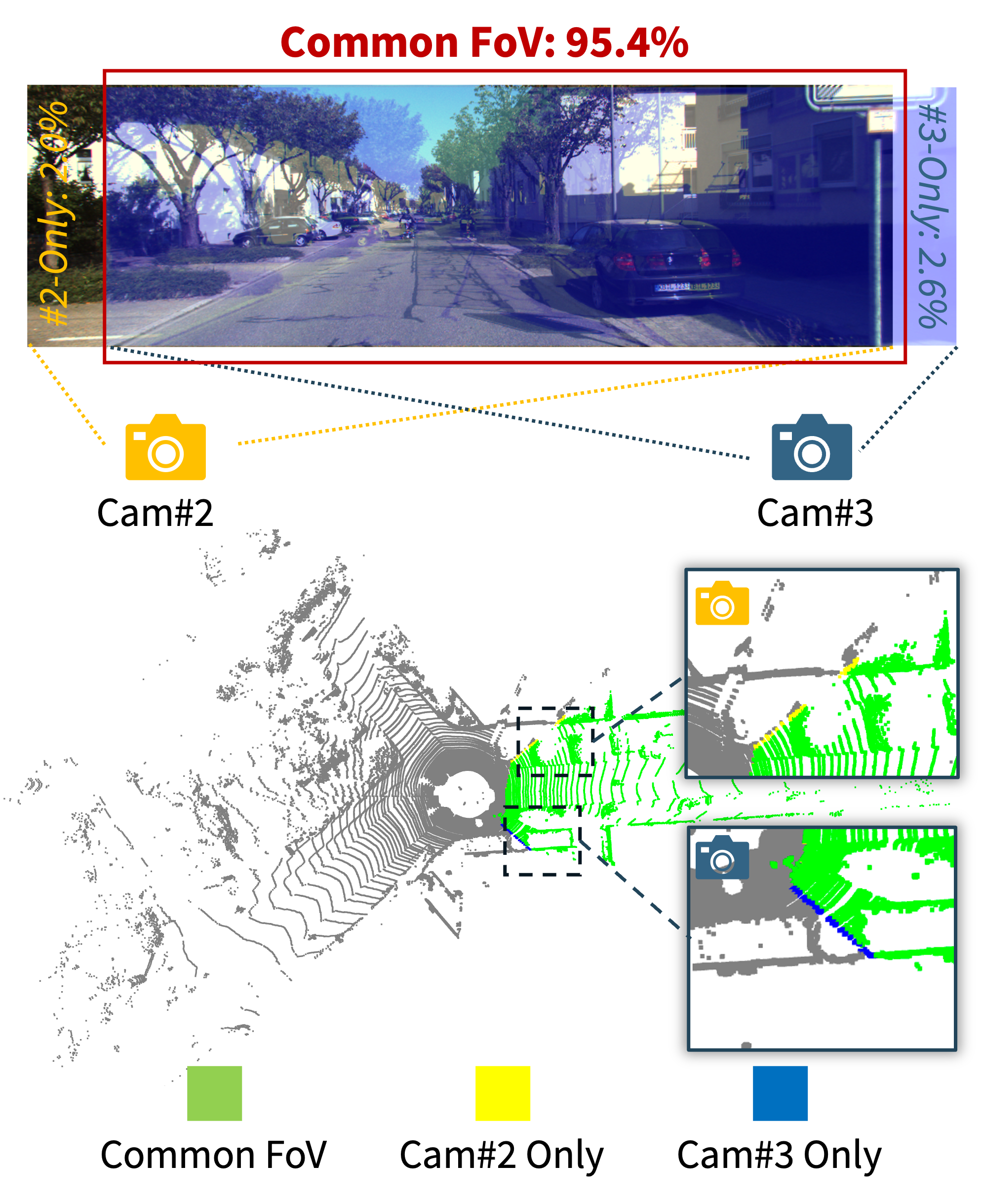}
    \caption{\textbf{Rationale for Single-View Image Usage on \kitti{}.} 
    \kitti{}~\citep{geiger2012we} provides only two front-facing cameras with substantial overlap in their field of view (FoV).
    We therefore use only the left camera's image per scan to avoid redundancy, since using both doubles the computational overhead while providing minimal additional information.
    Accordingly, we also use only one image for \nuscenes{}~\citep{caesar2020nuscenes} to enable fair comparison, quantifying the benefits of VFM-derived information on denser (64 beams in \kitti{}) and sparser (32 beams in \nuscenes{}) point clouds.
    }
    \label{fig:image_fov}
\end{figure}

\section{Dataset}
\label{sec:dataset}

We evaluate \mymethod{} on two standard outdoor benchmarks widely adopted for outdoor LiDAR point cloud registration~\citep{lu2021hregnet,liu2023regformer,zeng2025unlocking}, especially those focusing on the unsupervised registration of outdoor LiDAR data~\citep{liu2024extend,xiong2024mining}.

\begin{itemize}[leftmargin=*]
    \item \textbf{KITTI Odometry}~\citep{geiger2012we} (License: Creative Commons Attribution-NonCommercial-ShareAlike 3.0) provides 11 sequences with synchronized 64-beam LiDAR scans (Velodyne HDL-64E, 100\,m range) and stereo cameras, captured in German urban/highway environments. We follow standard splits~\citep{lu2021hregnet,qin2022geometric,zeng2025unlocking}: sequences 00--05 for training, 06--07 for validation, and 08--10 for testing.
    \item \textbf{nuScenes}~\citep{caesar2020nuscenes} (License: Creative Commons Attribution-NonCommercial-ShareAlike 4.0) contains 1000 diverse driving scenes from Boston and Singapore (850 train/val, 150 test~\citep{lu2021hregnet,huang2021predator,zeng2025unlocking}), featuring 32-beam LiDAR (70\,m range) and 6 surround-view cameras. Compared to \kitti{}, \nuscenes{} is \emph{more challenging}: sparser scans (32 vs.\ 64 beams), shorter range (70\,m vs.\ 100\,m), and greater scene diversity (complex intersections, varied lighting)---all stress-testing \mymethod{}'s ability to cope with scarcity of geometric information.
\end{itemize}

\begin{table}[tb]
    \centering
    \setlength{\tabcolsep}{2pt}
    \caption{\textbf{Field of View (FoV) Coverage Analysis on \kitti{}.} The percentage of LiDAR points covered by both cameras and by a single camera.
    We additionally report the maximum difference (\(\Delta_{\text{max}}\%\)) between using either camera only and using both cameras, which in theory represents the maximum potential information gain from using both cameras.
    }
    \begin{tabular}{lcccc}
        \toprule
        Seq. & Both (\%) & Left Only (\%) & Right Only (\%) & \(\Delta_{\text{max}}\%\) \\   
        \midrule
        00  & 16.59 & 16.11 & 16.18 & 0.48  \\
        01  & 16.22 & 15.97 & 15.89 & 0.33\\
        02  & 16.65 & 16.09 & 15.89 & 0.76\\
        03  & 16.57 & 16.12 & 16.23 & 0.45 \\
        04  & 16.52 & 16.07 & 16.25 & 0.45 \\
        05  & 16.56 & 16.08 & 16.14 & 0.48 \\
        \midrule
        Avg. & 16.52 & 16.07 & 16.10 & 0.49 \\
        \bottomrule
    \end{tabular}
    \label{tbl:kitti_fov}
\end{table}

\subsection{Rationale for Single-Camera Setup}
We use a single forward-facing camera to extract information from VFMs: the left rectified camera (`image\_2') for \kitti{} and the front-facing camera (`CAM\_FRONT') for \nuscenes{}. While multi-view images could provide richer information, we deliberately adopt a single-camera setup for three key reasons:
\begin{enumerate}[label=(\roman*),leftmargin=*,noitemsep,topsep=0pt]
    \item \textbf{Minimal Redundancy on \kitti.}
As \cref{fig:image_fov,tbl:kitti_fov} show, \kitti{}'s stereo cameras exhibit massive overlap: $>95\%$ of visible LiDAR points appear in \emph{both} views, yielding mostly $<0.6\%$ additional coverage (\(\Delta_{\text{max}}\%\)) from using both cameras, defined as:
\begin{equation}
\Delta_{\text{max}}\% = \text{Both} - \min(\text{Left Only}, \text{Right Only}) 
\end{equation}
This marginal gain does not justify doubling the computational overhead.

 \item \textbf{Fair Cross-Dataset Comparison.}
Using one camera on \emph{both} datasets isolates the impact of LiDAR characteristics (64-beam \kitti{} vs.\ 32-beam \nuscenes{}) from confounding effects of different camera coverage. This enables cleaner attribution of performance differences to \mymethod{}'s effectiveness on varying point densities, consistent with the view that improvements on \nuscenes{} stem from better handling of sparse data.

   \item \textbf{Challenging Stress Test.} A single-camera setup represents the \emph{minimal} scenario for VFM-derived information. If \mymethod{} succeeds here, it is likely to improve with richer input. This also mirrors practical deployments where cost constraints limit sensor configurations.
\end{enumerate}
Importantly, \mymethod{} is \emph{compatible} with multi-view inputs; \cref{sec:add_expr} demonstrates performance gains when incorporating additional cameras on \nuscenes{}.

\paragraph{Handling Points Outside the Camera Field-of-View}
\mymethod{} addresses partial LiDAR-camera coverage through its architectural design. During training, \adapter{} extracts information only for camera-visible points $\mathcal{V}^{\mathcal{P}} \subset \mathcal{P}$ via 3D-2D projection. It then propagates this sparse information to \emph{all} points through feature interactions (\cref{fig:pipeline}), allowing uncovered regions to benefit from geometric priors via spatial context. This helps address the challenges described in \cref{sec:methods} of the main paper.
At inference, the student operates solely on point clouds, requiring \emph{no} camera input and thus avoiding FoV limitations entirely.

\section{Implementation Details}
\label{sec:impl_details}

We implement \mymethod{} in PyTorch~\citep{paszke2019pytorch} and train on a \emph{single} NVIDIA RTX 3090 GPU (24GB). Hardware: Intel\textregistered{} Xeon\textregistered{} 2186 CPU, 512GB RAM, 4$\times$ RTX 3090 GPUs. We use MinkowskiEngine~\citep{choy20194d} as in the official FCGF implementation to ensure fair comparison with prior unsupervised work~\citep{liu2024extend,xiong2024mining}. Despite utilizing large VFMs during training, the total GPU memory footprint (VFM + registration model + auxiliary modules) remains under 22GB on \kitti{}, making \mymethod{} accessible with standard research hardware. All VFM-related modules are training-only and incur no inference overhead, matching the original registration model's deployment efficiency. 

\section{Experimental Setup}
\label{sec:expr_setup}

\subsection{Training and Hyperparameters}

The optimization strategy differs between the proposed components and the student registration model due to inherent differences in their architectures and training objectives.
To update the parameters of \adapter{}, we use the AdamW~\citep{loshchilov2017decoupled} optimizer with an initial learning rate of $1\times 10^{-5}$ and weight decay of $1 \times 10^{-3}$, a standard choice for attention-based architectures such as \adapter{}.
Learning rate warm-up is applied for the first 5 epochs, after which cosine learning rate decay is applied for each progressive training stage between $1\times 10^{-5}$ and $1\times 10^{-6}$.
The student's optimizer follows the original configuration in the paper of the respective registration network (\eg, SGD for FCGF\citep{choy2019fully}).
The voxel size and data augmentation settings remain consistent with the original papers of each registration network, ensuring fair comparison.
To ensure stability, we employ gradient accumulation and gradient clipping (max norm of 2.0) for the \adapter{} module.
During teacher--student training, the teacher model is updated via Exponential Moving Average (EMA) with a decay rate of $0.4$ per epoch, following existing practices~\citep{liu2024extend,xiong2024mining} to ensure fair comparison. We empirically set \(\lambda_{\mathcal{R}} = 0.2\) and \(\lambda_\text{\vfmanchoring} = 0.005\) for the losses, respectively.
The load-balancing loss weight \(\lambda_\text{load}\) is set to \(10^{-2}\), as in prior works~\citep{fedus2022switch}.
We train for 210 epochs with a batch size of 4 for \kitti{} and 6 for \nuscenes{}.

\subsection{Evaluation Protocols}

We adopt standard metrics from outdoor LiDAR registration efforts~\citep{qin2022geometric,zeng2025unlocking,huang2021predator}: \emph{Relative Rotation Error} (RRE) and \emph{Relative Translation Error} (RTE) measure accuracy on successful pairs, while \emph{Registration Recall} (RR) measures the success rate using thresholds $\mathrm{RRE}<5\degree\wedge \mathrm{RTE}<2\mathrm{m}$.

For challenging distant scenarios~\citep{liu2024extend,xiong2024mining} where overlap is minimal, we follow recent unsupervised work~\citep{liu2024extend,xiong2024mining} and report distance-binned metrics: $\mathrm{RR}@\left[d_1,d_2\right)$ denotes RR for pairs with inter-frame distance $d\in\left[d_1,d_2\right)$, and \emph{mean RR} (mRR) averages across the intervals $\{[5,10), [10,20), [20,30), [30,40), [40,50)\}$. This distance-based analysis is critical for outdoor scenarios: registration difficulty escalates dramatically with distance due to reduced overlap, increased sparsity, and geometric ambiguity.

Pseudo-label quality is measured by the teacher's \emph{Inlier Ratio} (IR) at the first teacher-student epoch (tIR@1\textsuperscript{st} Epoch)~\citep{liu2024extend,xiong2024mining}, directly reflecting supervision quality and correlating with final performance.

\subsection{Metrics Definitions}

\paragraph{Relative Rotation Error (RRE)} RRE measures the geodesic distance in degrees between the ground-truth rotation matrix $\mathbf{R}_{gt}$ and the predicted rotation matrix $\mathbf{R}_{p}$:
\begin{equation}
\text{RRE}(\mathbf{R}_p, \mathbf{R}_{gt}) = \arccos\left(\frac{\mathrm{trace}(\mathbf{R}_p^T \mathbf{R}_{gt}) - 1}{2}\right) \cdot \frac{180}{\pi}.
\end{equation}
This provides a measure of angular deviation regardless of rotation axis.

\paragraph{Relative Translation Error (RTE)} RTE measures the Euclidean distance in meters between the ground-truth translation vector $\mathbf{t}_{gt}$ and the predicted vector $\mathbf{t}_{p}$:
\begin{equation}
\text{RTE}(\mathbf{t}_p, \mathbf{t}_{gt}) = \|\mathbf{t}_p-\mathbf{t}_{gt}\|_2.
\end{equation}

\paragraph{Registration Recall (RR)} RR measures the percentage of point cloud pairs where both RRE and RTE are simultaneously below specified thresholds ($\text{RRE} < 5\degree$ and $\text{RTE} < 2\,\text{m}$). For a set of $M$ point cloud pairs, this is computed as:
\begin{equation}
    \text{RR}=\frac{1}{M}\sum_{i=1}^M \llbracket \text{RRE}_i < \tau_r \land \text{RTE}_i < \tau_t \rrbracket,
\end{equation}
where $\tau_r = 5\degree$ and $\tau_t = 2\text{m}$ are the rotation and translation thresholds, respectively, and $\llbracket \cdot \rrbracket$ is the Iverson bracket (1 if true, 0 if false). 
Following common practice~\citep{huang2021predator, choy2019fully}, the mean RRE and RTE are computed only over successfully registered pairs.

\paragraph{Mean Registration Recall (mRR)} To evaluate performance across different difficulty levels, we report recall over specific distance intervals, denoted as $\text{RR}@[d_1, d_2)$. The mRR is the average recall across the set of intervals $\mathcal{D}= \{[5,10), [10,20), [20,30), [30,40), [40,50)\}$:
\begin{equation}
    \text{mRR} = \frac{1}{|\mathcal{D}|}\sum_{[d_1,d_2)\in\mathcal{D}} \text{RR}@[d_1,d_2).
\end{equation}
This metric provides a comprehensive assessment of registration performance across varying difficulty levels, from easy nearby pairs to challenging distant pairs with minimal overlap.

\paragraph{Inlier Ratio (IR)} To measure the quality of generated pseudo-labels, we report the Inlier Ratio of the teacher model's correspondences at the beginning of teacher-student training, denoted as ``tIR@1\textsuperscript{st} Epoch''. This is computed as the percentage of correspondences that satisfy the spatial compatibility criterion (\ie, the ground-truth transformation aligns the correspondence within a distance threshold; we set the threshold as 0.3 for \kitti{} following \citet{xiong2024mining,liu2024extend}). Higher IR values indicate more reliable pseudo-labels, which lead to better student model learning.

\section{Details on Design Choices on \mymethod}
\label{sec:design_choices}

\subsubsection{Discussions of the Mixture of Staged Experts}
\label{sec:impl_adapter}

Ablations (main paper \cref{tbl:ablation}) support our design choices: removing dynamic routing causes the \emph{largest} single-component performance drop of pseudo-label quality; simpler fixed-depth schedules (\eg, the linearly-falling strategy, which contradicts the behavior observed in \cref{fig:moedepth}) underperform. The staged expert formulation creates a clear abstraction hierarchy in which deeper experts refine the outputs of shallower ones, enabling specialized cascades that filter confounding signals while preserving geometric cues. Without this hierarchical structure, the model can struggle to separate reliable information from noise, increasing the risk of feature-space collapse (\cref{fig:qual}).

\paragraph{Detailed Architecture}
The \adapter{} module comprises a stack of $L_e$ blocks forming staged experts and a lightweight router.
\begin{itemize}[leftmargin=*]
    \item \textbf{Expert Blocks:} Each block follows standard Transformer~\citep{ranftl2021vision} design and contains a cross-attention layer, enabling global interaction between the point features and the information, as depicted in Fig.~\ref{fig:moe_concept} of the main paper. We apply standard positional encodings~\citep{dosovitskiy2020image} to the point features to enhance spatial awareness. The cross-attention allows the model to learn complex relationships between the visual and geometric information, which is crucial for effective fusion and adaptation to the registration task.
    \item \textbf{Router:} The router $\mathcal{R}$ is implemented as a multi-layer perceptron (MLP). 
    It takes a point's original feature as input and produces a softmax distribution over the $L_e$ experts, which is used to select and weight the top-$k_e$ experts for that point.
\end{itemize}
\paragraph{Losses}
During teacher--student training, the \adapter{} module is trained with the original registration loss (\eg, Hardest Contrastive Loss~\citep{choy2019fully} or Circle Loss~\citep{bai2020d3feat,huang2021predator}, depending on the registration network) and a load-balancing loss~\citep{fedus2022switch}. The overall loss is defined as:
\begin{equation}
\mathcal{L}_\text{teacher}= \mathcal{L}_\text{reg} + \lambda_\text{load} \cdot \mathcal{L}_\text{load}.
\end{equation}
We use the pseudo-labels mined by \plfilter{} for the registration loss $\mathcal{L}_\text{reg}$, and $\lambda_\text{load}$ is a hyperparameter that balances the two losses.
In our experiments, we follow~\citet{fedus2022switch} to set the hyperparameters for this load-balancing loss.

\section{Involved Registration Networks}
\label{sec:networks}

To assess the scalability and versatility of \mymethod{}, we extensively evaluate it on three representative deep learning models covering various model sizes and architectural paradigms: the fully-convolutional FCGF~\citep{choy2019fully}, the attention-based Predator~\citep{huang2021predator}, and the joint detection-description D3Feat~\citep{bai2020d3feat}.
Table~\ref{tbl:models} summarizes these models.
We provide brief architectural descriptions below; please refer to the original papers for complete details.

\begin{table}[tb]
    \centering
    \caption{Summary of registration models used in our experiments.}
    \begin{tabular}{clc}
        \toprule
        Model  & Architectural Design Paradigm & \#Param. (M) \\   
        \midrule
        FCGF\citep{choy2019fully}  & Fully Convolutional & 8.76 \\
        D3Feat\citep{bai2020d3feat}  & Joint Detection \& Description & 14.79 \\
        Predator\citep{huang2021predator} & Attention-based & 22.77 \\
        \bottomrule
    \end{tabular}
    \label{tbl:models}
\end{table}

\subsection{Detailed Network Architectures}

\begin{figure*}[tb]
  \centering
  \includegraphics[width=0.9\textwidth]{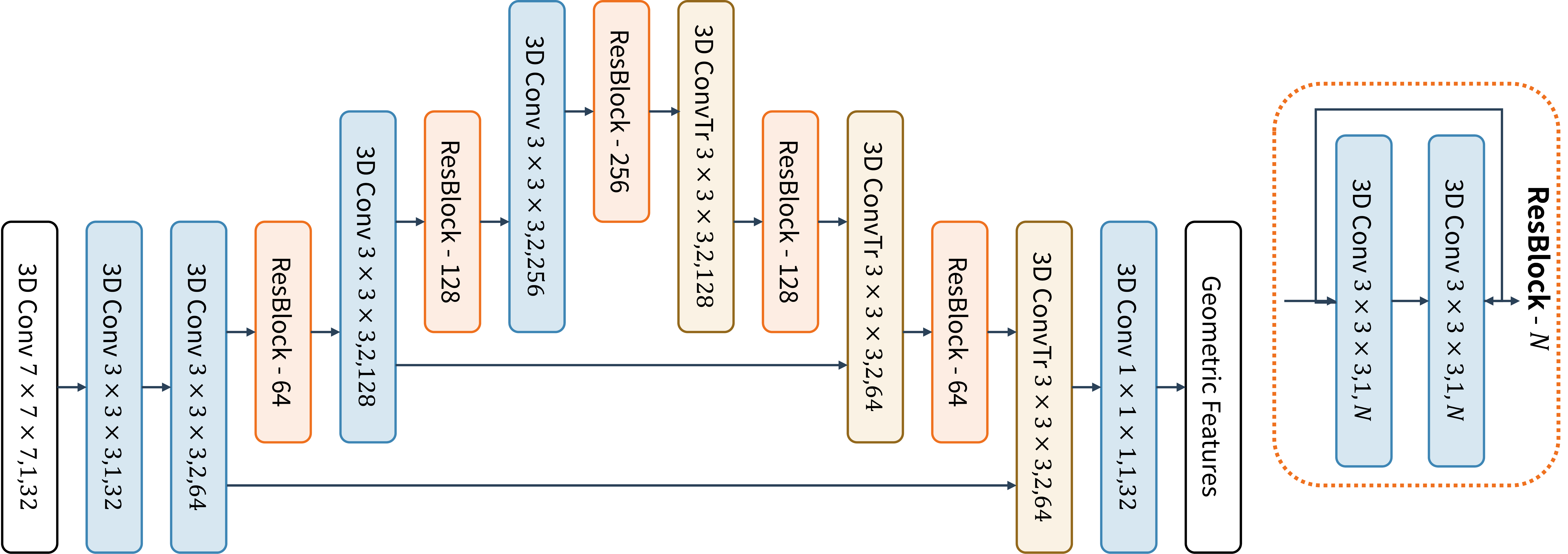} 
  \caption{\textbf{The Architecture of FCGF~\citep{choy2019fully}.} The network uses a symmetric Res-UNet encoder-decoder structure with sparse convolutions and skip connections to generate per-point feature descriptors.}
  \label{fig:fcgf}
\end{figure*}

\paragraph{FCGF}
The primary registration network used in our experiments is FCGF~\citep{choy2019fully}, a widely-adopted baseline in unsupervised point cloud registration~\citep{liu2024extend,xiong2024mining}. As depicted in Figure~\ref{fig:fcgf}, its architecture is based on a Res-UNet structure implemented using sparse convolutions to efficiently process sparse 3D data. The network features a symmetric encoder-decoder design with three levels of skip connections that preserve fine-grained geometric details across scales. The encoder progressively downsamples the input through strided convolutions while increasing the feature dimension, and the decoder upsamples features back to the original resolution. After the final convolutional layer, the output features are L2-normalized to produce unit-length descriptors suitable for correspondence matching via inner product or cosine similarity.

\paragraph{D3Feat}
D3Feat~\citep{bai2020d3feat} introduces a joint learning framework that simultaneously performs dense feature detection and description within a single network. 
The architecture is based on a convolutional UNet-like structure with skip connections that operates directly on unstructured point clouds. 
A key innovation of D3Feat is its dual-role design: a single network outputs a dense feature map that serves both to derive L2-normalized feature descriptors and to compute keypoint detection scores. 

The detection score for each point is computed as $s_{i}=\max_{k}(\alpha_{i}^{k}\beta_{i}^{k})$, combining a density-invariant saliency score ($\alpha_{i}^{k}$) and a channel-wise max score ($\beta_{i}^{k}$):
\begin{equation}
\textstyle
\begin{aligned}
\alpha_{i}^{k}&=\ln(1+\exp(D_{i}^{k}-\frac{1}{|N_{x_{i}}|}\sum_{x_{j}\in N_{x_{i}}}D_{j}^{k})),  \quad
\beta_{i}^{k}&=\frac{D_{i}^{k}}{\max_{t}(D_{i}^{t})},
\end{aligned}
\end{equation}
where $D_{i}^{k}$ is the $k$-th channel of the dense feature at point $i$, and $N_{x_{i}}$ denotes the neighborhood of point $x_i$.
This formulation makes the detector robust to varying point densities commonly found in outdoor LiDAR data. 
Joint optimization is enabled by a self-supervised \emph{detector loss}, which is guided by on-the-fly feature matching results during training, alongside a standard contrastive loss for the descriptors.
Please refer to the original paper~\citep{bai2020d3feat} for complete details.

\paragraph{Predator}
Predator~\citep{huang2021predator} is a sophisticated registration model specifically designed for low-overlap point cloud pairs, which are common in outdoor scenarios. 
Its architecture employs a two-stream encoder-decoder network, distinguished by a novel \emph{overlap-attention module} in the bottleneck that enables early co-contextual information exchange between the latent superpoint representations of the two input point clouds.

After a standard convolutional backbone extracts hierarchical features, the model employs a series of graph neural network blocks and cross-attention blocks to condition the features of each point cloud on the other.
This cross-conditioning allows the network to reason about correspondences and overlap regions jointly.
Due to the large number of parameters introduced by these attention-based components (22.77M total, nearly $3\times$ FCGF's 8.76M), Predator is challenging to train in an unsupervised manner, a challenge that \mymethod{} specifically addresses.

From these conditioned features, the model computes not only overlap scores ($o$) for each superpoint but also \emph{cross-overlap scores}, which estimate the overlap probability of a superpoint's correspondence in the other cloud, formulated as:
\begin{equation}
\tilde{o}_{i}^{P'} = w_{i}^{T}o^{Q'},
\end{equation}
where $w_i$ are the attention weights derived from the cross-attention module.
The decoder then upsamples these conditioned representations to produce final per-point feature descriptors, along with refined overlap ($o$) and matchability ($m$) scores that guide a probabilistic sampling strategy during correspondence establishment.
During training, in addition to the Circle Loss~\citep{huang2021predator} for guiding feature learning, Predator introduces an \emph{overlap loss} and a \emph{matchability loss} to optimize the overlap and matchability predictions, respectively.
Please refer to the original paper~\citep{huang2021predator} for complete details.

\section{Discussion On \cref{tbl:scalevfm}}
\label{sec:cnn_failure}

The convergence failure of EfficientNet-B7 (main paper \cref{tbl:scalevfm}, row e) is \emph{unlikely} due to a deficiency in \mymethod{}'s design. Instead, it is consistent with our core hypothesis: \emph{success depends on inherent geometric priors in VFMs, not merely model capacity or the availability of additional modalities.}

In \cref{tbl:scalevfm},
DINOv2 (86M params) succeeds (86.2 mRR), while EfficientNet-B7 (66M params) fails to converge. Both are general-purpose vision models with comparable capacity, yet only DINOv2 works. A plausible explanation lies in the geometric priors encoded in these models:
DINOv2's web-scale self-supervised training with sophisticated augmentations implicitly embeds geometric understanding, enabling depth estimation and correspondence matching via linear probing as shown in their paper~\citep{oquab2023dinov2}. EfficientNet-B7, trained solely with supervised classification on ImageNet, learns to be \emph{invariant} to geometric transformations (rotations, scales, viewpoints), which is precisely the cues critical for registration. Its cross-entropy objective provides \emph{little incentive} to capture geometric relationships.

\begin{figure}[tb]
  \centering
  \vspace{-0.1cm}
  \includegraphics[width=0.45\linewidth]{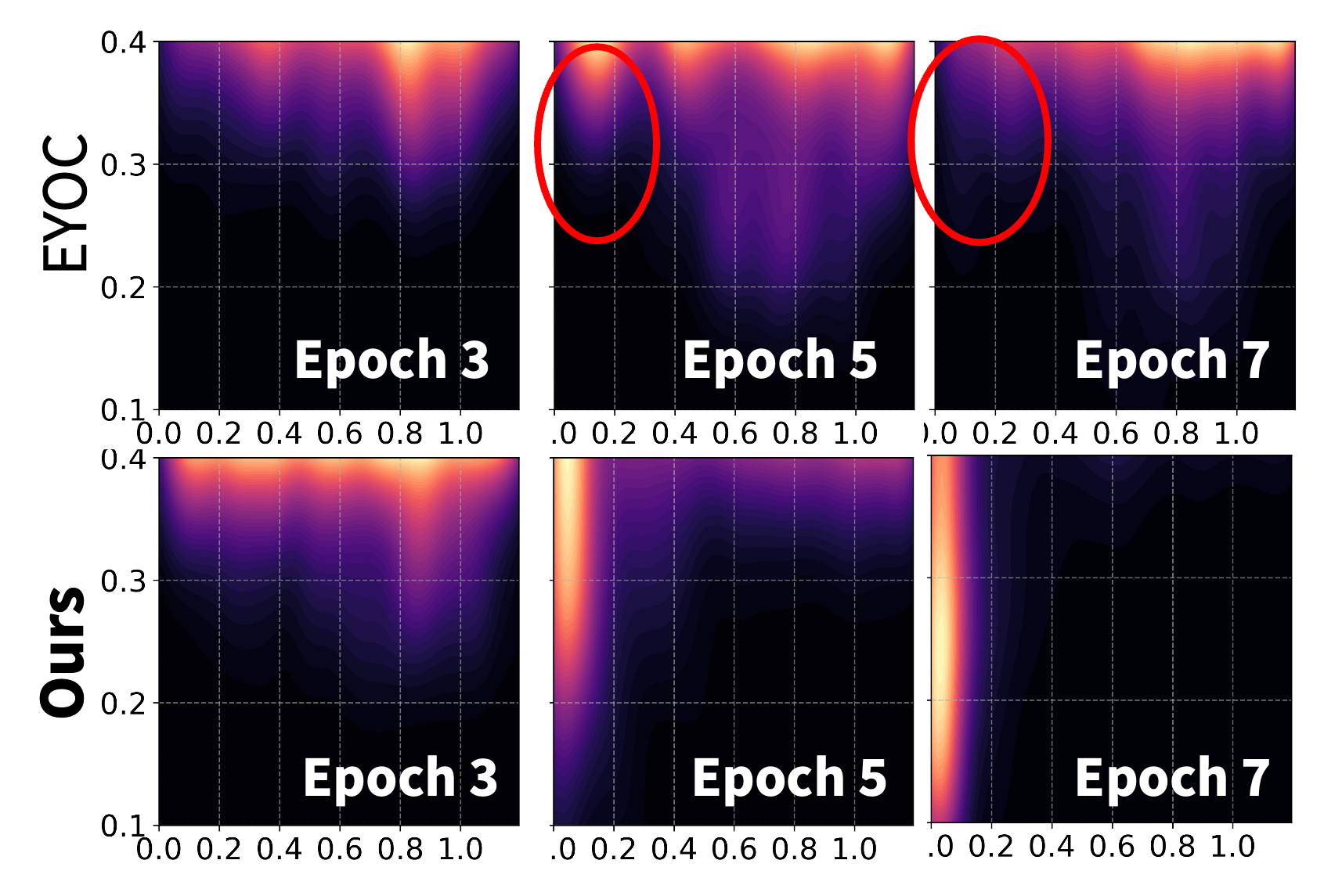}
  \vspace{-0.1cm}
  \caption{\textbf{Distributions of \(d_f\) (\(y\) axis) vs. \(d_g\) (\(x\) axis)} show the stabilized training process in early epochs. Our method (Bottom) maintains a concentrated distribution of high feature similarity for geometrically correct correspondences, while EYOC (Top) suffers from feature-space collapse, dispersing the distribution. The color intensity indicates the density in each region.}
  \label{fig:qual}
\end{figure}

\paragraph{Why This Supports \mymethod{}}
\mymethod{}'s premise is to extract and leverage inherent geometric priors from VFMs, \ie, priors that enable 3D scene understanding, cross-view correspondence, and geometric consistency from 2D observations~\citep{el2024probing,wu2025geometry}. Visual-geometric VFMs (VGGT, DAMv2) perform strongly via explicit visual-geometric training; DINOv2 succeeds via implicit geometric learning at scale.
When the visual model lacks such geometric information (as in the EfficientNet case), \mymethod{}'s components may struggle to extract useful signals: \adapter{}'s adaptive integration assumes \emph{some} reliable geometric cues to filter; \plfilter{}'s perceptual consistency requires cross-view geometric coherence. Without these, pseudo-labels degrade, increasing the risk of feature-space collapse (\cref{fig:qual}). The convergence failure is thus consistent with the view that our framework's performance depends on the availability of geometric priors in the visual model.

\section{Additional Experimental Results}
\label{sec:add_expr}

\subsection{\adapter's Efficacy as a Feature-Space Stabilizer}
\label{app:feature_stabilizer}
\adapter{} stabilizes the difficult early phase of unsupervised training on the extremely sparse and irregular point clouds from \nuscenes{}. 
We attribute this to its effective integration of VFM-derived priors.
Fig.~\ref{fig:qual} shows the distribution of feature-space similarity \(d_f\! =\cos(\mathbf{f}^{\mathbf{p}_i}, \mathbf{f}^{\mathbf{q}_j})\) versus ground-truth geometric residual \(d_g\! =\! \|(\mathbf{R}_\text{gt}\mathbf{p}_i\!+\!\mathbf{t}_\text{gt})\! -\!\mathbf{q}_j\|_2\!\) for all point pairs on the \nuscenes{} dataset.
A top-left, \emph{densely concentrated} region (indicated by lighter colors) reflects a \emph{well-structured feature space} in which geometrically correct correspondences exhibit high feature similarity.
In early training, EYOC suffers from feature-space ``collapse'': its initially learned features degrade within a few epochs, dispersing the high-density region. 
\mymethod{} maintains a stable, increasingly concentrated distribution, demonstrating the benefits of \adapter{} in addressing data sparsity and irregularity.

\subsection{Quantitative Results}

\begin{table}[tb]
  \centering
  \caption{Spatial Compatibility Measure Choices in \plfilter{}}
  \small{
  \begin{tabular}{lccc}
    \toprule
    & \scpcr & FastMAC & PointDSC \\
    \midrule
    tIR@1\textsuperscript{st} Epoch & 82.8  & 82.1  & 81.7  \\
    Time(s) Per Pair & 0.63 & 0.55 & 0.67 \\
    \bottomrule
  \end{tabular}}
  
  \label{tbl:poseest}
\end{table}

\paragraph{Spatial Compatibility Measure Choices in \plfilter{}}
\cref{tbl:poseest} shows consistent results across three spatial compatibility methods: our default \(\text{SC}^2\)~\citep{chen2022sc2}, graph-based FastMAC~\citep{zhang2024fastmac}, and learning-based PointDSC~\citep{bai2021pointdsc} (with official \kitti{} pretrained weights). All achieve comparable pseudo-label quality (tIR@1\textsuperscript{st} Epoch $\sim$82\%) and similar training efficiency. This confirms that \plfilter{}'s effectiveness stems from its \emph{perceptual consistency scoring} rather than the specific geometric filter chosen. The VFM-derived perceptual score provides complementary signals that enhance pseudo-label quality regardless of the underlying robust estimator.

\begin{table}[tb]
  \centering
  \setlength{\tabcolsep}{2.5pt}
  \caption{\textbf{Scaling with Different Registration Models on \nuscenes.} \#Params denote the number of parameters of the registration model. }
  \label{tbl:scale_nuscenes}
  \small{
  \begin{tabular}{lccccccc}
    \toprule
    \multirow{2}{*}{Model} & \multirow{2}{*}{\#Params}  & \multirow{2}{*}{VFM} & \multirow{2}{*}{mRR} & \multicolumn{3}{c}{$d\in [40, 50)$} \\
    \cmidrule{5-7}
    & & & & RR & RRE & RTE  \\
    \midrule
    FCGF & 8.76 & \multirow{3}{*}{DAMv2} &  72.0 & 45.5 & 0.54 & 0.31 \\
    D3Feat & 14.79 & & 76.9 & 51.4 & 0.51 & 0.29\\
    Predator & 22.77 & & 69.3 & 36.8 & 0.63 & 0.33\\
    \bottomrule
  \end{tabular}}
\end{table}

\paragraph{Adaptability Across Registration Models on \nuscenes{}}
\cref{tbl:scale_nuscenes} evaluates \mymethod{} with different registration models (all using the DAMv2 VFM) on the challenging \nuscenes{} dataset. D3Feat achieves the best performance, benefiting from its joint detection-description framework and consistent with \kitti{} observations. Notably, Predator's 69.3 mRR represents a \emph{notable improvement}: in our experiments, prior unsupervised methods struggle to train this high-capacity model (22.77M params) on \nuscenes{}'s sparse 32-beam data, yet \mymethod{} produces reasonable results. This indicates improved scalability while leaving room for future refinement in leveraging sophisticated architectures for unsupervised outdoor LiDAR registration.

\begin{table}[tb]
  \centering
  \setlength{\tabcolsep}{4pt}
  \caption{\textbf{Impact of Using Multiple Camera Views in \adapter{}.} Results are reported on \kitti{} and \nuscenes{} datasets.}
  \label{tbl:multiview}
  \small{
  \begin{tabular}{llcc}
    \toprule
    Configuration & Dataset & mRR & RR$@[40, 50)$m \\
    \midrule
    Single View (Default) & \multirow{2}{*}{\kitti} & 86.5 & 63.3  \\
    Dual View & & 86.7 & 63.8  \\
    \midrule
    Single View (Default) & \multirow{2}{*}{\nuscenes} & 72.0 & 45.5 \\
    Dual View & & 77.1 & 59.5  \\
    \bottomrule
  \end{tabular}}
\end{table}

\paragraph{Using Multiple Camera Views}
\cref{tbl:multiview} demonstrates \mymethod{}'s flexibility with multi-view inputs. On \kitti{}, dual stereo cameras provide minimal gain (86.5$\rightarrow$86.7 mRR), consistent with our single-camera justification (\cref{tbl:kitti_fov}). On \nuscenes{}, dual cameras (front+back) yield clear improvements (72.0$\rightarrow$77.1 mRR, 45.5$\rightarrow$59.5\% RR@[40,50)), indicating that \mymethod{} can exploit richer information when available. This asymmetry is expected: \nuscenes{}'s 360\textdegree{} camera array has less overlap than \kitti{}'s forward-facing stereo pair, making additional views more informative.

\begin{table}[tb]
  \centering
  \setlength{\tabcolsep}{1.2pt}
  \caption{
  \textbf{Additional Generalizability Results from \kitti{} to \nuscenes{} Compared with Supervised Methods.} 
  The best \emph{unsupervised} results are highlighted in \textbf{bold}.}
  \label{tbl:addgen}
  \small{\begin{tabular}{lccccccc}
    \toprule
    \multirow{2}{*}{Method} & \multirow{2}{*}{mRR} & \multicolumn{5}{c}{RR$@ d\in$}  \\
    \cmidrule{3-7}
    & &  $\left[5, 10\right)$ & $\left[10, 20\right)$ & $\left[20, 30\right)$ & $\left[30, 40\right)$ & $\left[40, 50\right)$ \\
    \midrule
    \multicolumn{7}{l}{\textit{Supervised Methods}} \\
    FCGF  & 60.1 & 93.9 & 84.5 & 58.9 & 39.2 & 23.9 \\
    FCGF+C & 60.3 & 95.9 & 84.5 & 61.1 & 35.8 & 24.1	\\
    Predator & 32.9 & 91.1 & 50.2 & 11.2 &5.9 & 6.1\\
    \midrule
    \multicolumn{7}{l}{\textit{Unsupervised Methods}} \\
    EYOC  & 55.3 & 96.2 & 75.6 & 58.7 & 26.6 & 19.7\\
    RIENet  & 46.2 & 83.3 & 73.2 & 43.5 & 19.8 & 11.1 \\
    INTEGER &  62.5 & 97.5 & 84.6 & 62.6 &  37.8 & 30.2 \\
    \rowcolor{blue!8}\mymethod & \best{66.1} & \best{99.5} & \best{87.6} & \best{68.2} & \best{40.5} & \best{34.5}   \\
    \bottomrule
  \end{tabular}}
\end{table}
\paragraph{Additional Generalizability Baselines}
\cref{tbl:addgen} extends the main paper's generalization results with additional supervised baseline comparisons. \mymethod{} achieves 66.1 mRR when transferring \kitti{}$\rightarrow$\nuscenes{}, outperforming all unsupervised methods and several supervised baselines in the challenging cross-dataset transfer.

Interestingly, FCGF generalizes better than when trained from scratch on \nuscenes{}, a phenomenon also observed in prior work~\citep{liu2024extend,xiong2024mining}, potentially attributable to \nuscenes{}'s lower resolution (32 beams, 70\,m range) making direct training harder. \mymethod{} performs well in \emph{both} scenarios, with strong generalization and competitive from-scratch training results (main paper \cref{tbl:overallperf}). By leveraging VFM geometric priors via \adapter{}+\plfilter{}, \mymethod{} learns robust features even from very sparse data, supporting its applicability across diverse LiDAR configurations.

\subsection{Additional Qualitative Results}

\begin{figure*}[tb]
  \centering
  \includegraphics[width=0.9\textwidth]{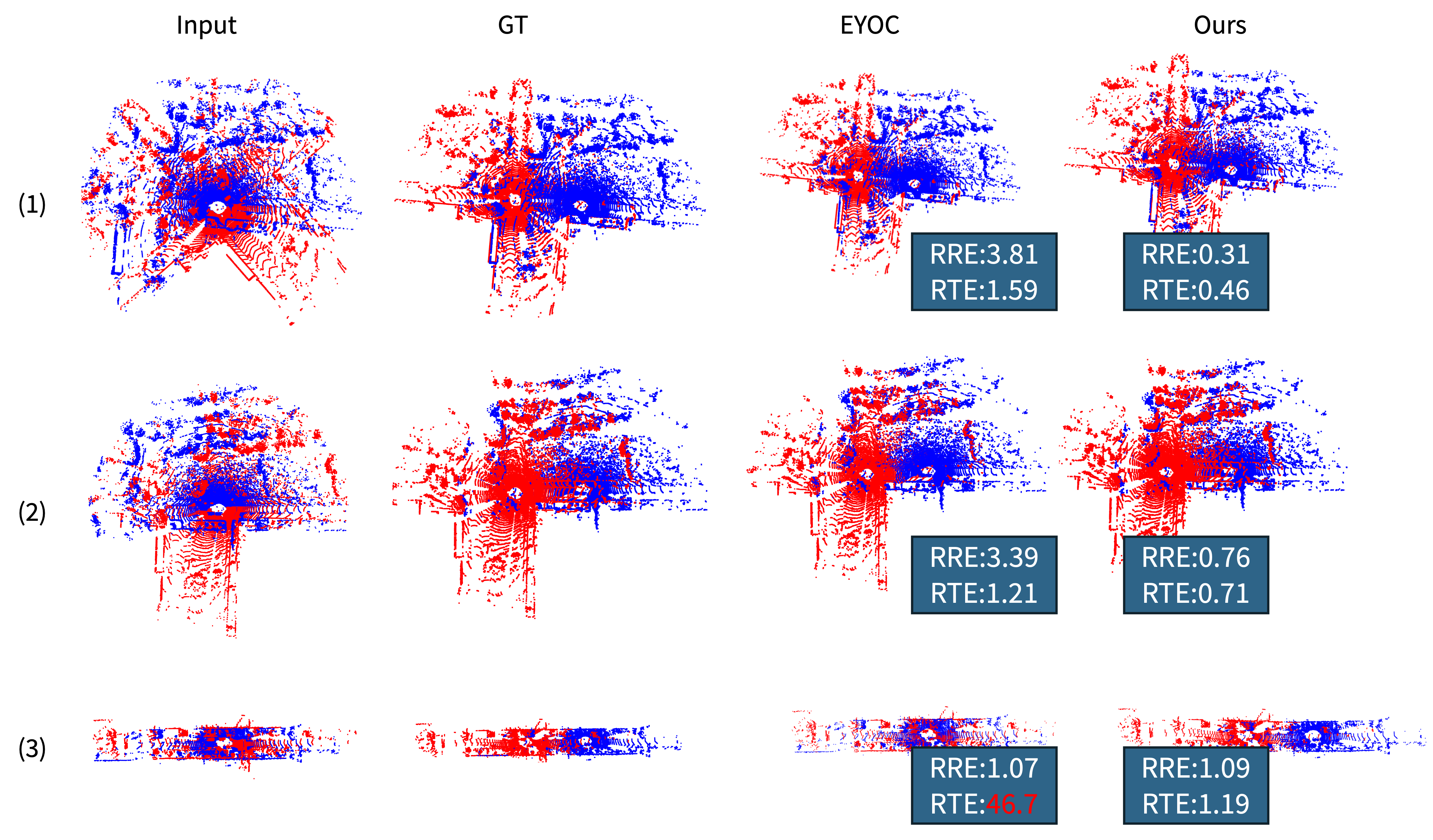}
  \caption{\textbf{Qualitative Registration Results on \kitti{} with Frame Distances \(d\in [40, 50]\)m.} We visualize challenging low-overlap registration scenarios. \mymethod{} often achieves alignments that are visibly closer to the ground truth compared to the baseline method, especially in cases with simple and repetitive structures that are prone to producing ambiguous matching (Sample (3)).}
  \label{fig:qualitative_suppl}
\end{figure*}

\cref{fig:qualitative_suppl} visualizes \kitti{} registration at $d\in[40,50)$\,m---a challenging low-overlap regime. \mymethod{} often produces alignments visibly closer to ground truth than the strong baseline EYOC~\citep{liu2024extend}, where the baseline struggles. Notably, Sample~(3) demonstrates robustness to repetitive structures (roads, buildings) that are prone to ambiguous matching, since \mymethod{}'s VFM-enhanced features help resolve such ambiguities.

\section{Limitations, Broader Impact, and Future Directions}
\label{sec:limitations}

While \mymethod{} substantially advances unsupervised registration scalability and enables the training of larger models~\citep{huang2021predator} than prior work~\citep{liu2024extend,xiong2024mining}, a performance gap remains for very high-capacity architectures such as Predator~\citep{huang2021predator} relative to simpler models like FCGF. This may stem from: (1)~residual pseudo-label noise from \plfilter{} (though substantially reduced compared to prior methods), which is amplified by larger parameter spaces; and (2)~Predator's architectural sensitivity to noisy early-stage supervision.

Future work could explore multi-stage pseudo-label refinement for iterative quality improvement. Additionally, extending \mymethod{} to incorporate temporal consistency across longer sequences (beyond pairwise registration) could further enhance pseudo-label quality by leveraging multi-frame geometric constraints. These directions could help unlock the full potential of sophisticated modern registration architectures in unsupervised settings. 

\paragraph{Broader Impact Statement}
This work aims to improve unsupervised LiDAR point cloud registration by transferring visual-geometric priors, reducing reliance on expensive pose annotations while preserving inference efficiency. The primary positive impact lies in enabling more robust 3D perception and mapping for robotics and autonomous systems, which can enhance safety and reliability. 
Our research does not involve personal data or human subjects, and we will release code and training details to support transparency and reproducibility.
We acknowledge that, in its current form, our method shares the limitations of the visual foundation models it relies on, which may restrict its robustness in safety-critical environments.
As these limitations are not specific to our method but rather inherent to the underlying foundation models, we believe there are no particular societal consequences that we must specifically highlight here.

\end{document}